\pdfoutput=1

\documentclass[10pt,twocolumn,letterpaper]{article}

\usepackage[pagenumbers]{cvpr} %

\usepackage{microtype}

\definecolor{cvprblue}{rgb}{0.21,0.49,0.74}
\usepackage[pagebackref,breaklinks,colorlinks,allcolors=cvprblue]{hyperref}
\def\confName{CVPR}
\def\confYear{2027}

\title{mcDINO: Revisiting the Need for \\ Domain-Specific Pretraining in Scientific Imaging}

\renewcommand{\thefootnote}{\fnsymbol{footnote}}

\author{
Paul J\"unger$^{1,*\dagger}$ \quad
Matilde Fonseca$^{2,*}$ \quad
Neerav Karani$^{2}$ \quad
Moritz Stammel$^{2}$ \\
Alejandro Ungria Hirte$^{2}$ \quad
Patrick Schelb$^{2}$ \quad
Jacob Murray$^{2}$ \quad
Jonas Kohler$^{2}$ \\[4pt]
$^{1}$Cornell University \qquad $^{2}$vir\textit{dx}@QuantCo
}

\begin{document}
\twocolumn[{\renewcommand\twocolumn[1][]{#1}\maketitle\newlength\teaserw\setlength\teaserw{2.727in}
\begin{center}
\begin{minipage}[b]{\teaserw}\includegraphics[width=\teaserw]{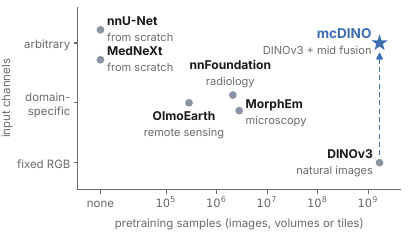}\llap{\makebox[\teaserw][l]{\raisebox{1.48in}[0pt][0pt]{\footnotesize\textbf{(a)}}}}\\[9pt]\includegraphics[width=\teaserw]{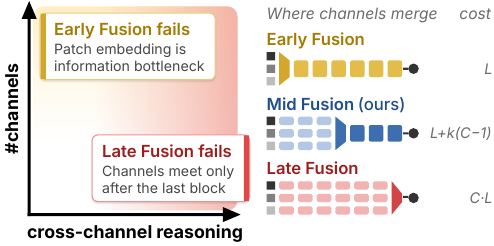}\llap{\makebox[\teaserw][l]{\raisebox{1.39in}[0pt][0pt]{\footnotesize\textbf{(b)}}}}\end{minipage}\hfill\includegraphics[height=3.07in]{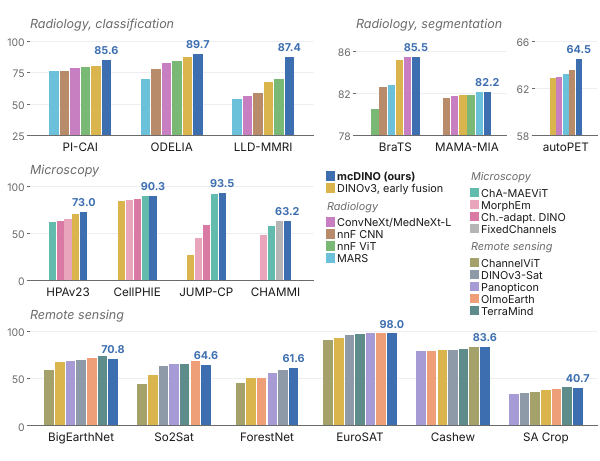}\llap{\makebox[4.0in][l]{\raisebox{2.97in}[0pt][0pt]{\footnotesize\textbf{(c)}}}}
\end{center}
\vspace{-0.6em}
\captionof{figure}{\textbf{We propose multichannel DINO (mcDINO), which adapts an RGB foundation model to multichannel scientific images, and is competitive with the state of the art on 16 datasets in three fields.}
(a) Existing models have either pretraining at scale or the flexibility to work with arbitrary channels; mcDINO has both, and with our proposed adaptation recipe it reaches the results in (c).
(b) Fusion depth is a key design choice. Early fusion merges all channels in the patch embedding and fails as the number of channels grows; late fusion merges them after the last block and fails when the task needs reasoning across channels.
Mid fusion processes each channel separately in the first $k$ blocks and the fused channels in the remaining blocks.
Cost: block evaluations per image in a ViT with $L$ blocks and $C$ channels.
(c) Scores of mcDINO, early fusion DINO and the strongest specialized baselines of each field, in each benchmark's metric.}
\label{fig:teaser}
\vspace{1em}}]
\footnotetext[1]{Equal contribution.}
\footnotetext[2]{Work done during an internship at vir\textit{dx}.}
\setcounter{footnote}{0}
\renewcommand{\thefootnote}{\arabic{footnote}}

\begin{abstract}
Scientific imaging increasingly relies on foundation models pretrained on domain-specific data. Yet such datasets are costly to assemble, and since channels vary in number and meaning even within a field, the resulting models do not always transfer across datasets. We revisit the question of whether domain-specific pretraining is necessary at all by adapting a single foundation model pretrained on natural images, which are far more abundant. Such models expect three color channels, and we find that the fusion depth, i.e. where in the backbone the channels of a scientific image are combined, decides whether the adaptation works. In controlled experiments, early fusion breaks down as channels are added, and late fusion as tasks require reasoning across channels. We therefore propose multichannel DINO (mcDINO), which adapts DINOv3 through mid fusion: the first blocks process each channel separately, the remaining blocks process them jointly. Channel representations are most aligned near the best fusion depth, which gives a label-free starting point for choosing it on new datasets. Mid fusion outperforms early fusion on all 15 benchmarks where we compare them, with a median gain of 3.1 points overall and 6.1 points on datasets with six or more channels. Without any domain-specific pretraining, mcDINO is best or within one point of the best specialized model on 14 of 16 multichannel benchmarks across microscopy, remote sensing and radiology. In radiology, it also outperforms the best entries with published methods on the hidden test sets of the PI-CAI and MAMA-MIA challenges. The exception is H\&E histopathology, where millions of slides share one standardized stain and pathology foundation models stay ahead. These findings suggest that domain-specific pretraining pays off where very large pretraining corpora share the channels of the downstream task. Elsewhere, adapting a natural-image model is the far cheaper alternative. Code is available at \url{https://github.com/virdx/mcdino}.
\end{abstract}
    
\section{Introduction}
\label{sec:intro}

Scientific images often record several physical measurements of the same object,
\eg MR sequences in \textit{radiology}, fluorescent stains in \textit{microscopy} or spectral bands in \textit{remote sensing}~\cite{turkbey2019prostate,thul2017subcellular,zhu2020so2sat}.
Tasks such as grading a tumor, locating a protein or mapping land cover require reasoning over all acquisitions jointly.
We refer to such data as \textbf{multichannel scientific images}, each image a \textbf{channel}.
Unlike the colors in natural images, these channels do not follow a shared convention:
their number and meaning depend on field and dataset~\cite{bray2016cell,lin2018highly,guanter2015enmap,menze2015multimodal}.

Models are thus rarely shared between fields, and often not even across datasets.
They are either trained from scratch on target data~\cite{isensee2021nnu,roy2023mednext}
or pretrained on large domain-specific datasets~\cite{harsy2026nnfoundation,agrawal2026chammi,waldmann2025panopticon}.
This works well when data are abundant and the channels are constant, as for RGB and H\&E-stained histopathology~\cite{chen2024towards,xu2024whole}.
It is however expensive for multichannel scientific images, transferring poorly to other channel configurations~\cite{chen2023chammi,xiong2024neural} and improving only slightly over training from scratch~\cite{harsy2026nnfoundation,qiu2026large}.

These observations raise a fundamental question: to what extent does scientific imaging require domain-specific pretraining, and to what extent can the representations learned from natural images be reused through appropriate architectural adaptation?

Vision foundation models for natural images are pretrained on billions of diverse images~\cite{simeoni2025dinov3}.
They are general enough to be competitive on many medical tasks even without fine-tuning~\cite{liu2025does}.
However, pretraining is on RGB images, whose three channels are strongly correlated.
Multichannel scientific images therefore cannot be fed to these models directly.

We identify the \textbf{fusion depth}, \ie where in the backbone the channels are combined, as a key design choice when using RGB foundation models for multichannel scientific images.
Most existing methods fuse the channels at either end of the backbone (Fig.~\ref{fig:teaser}b)~\cite{snoek2005early,baltrusaitis2019multimodal}.
Early fusion stacks all channels at the input, where a single linear patch embedding has to compress them into one token per patch~\cite{mazher2026towards,lacoste2023geo}.
This compression becomes harder to learn as the number of channels grows.
Late fusion passes each channel through the entire backbone separately and combines the features only in the task head~\cite{agrawal2026chammi,liu2026revisiting}.
Here, the backbone cannot do cross-channel reasoning.
Continuous fusion avoids both problems by letting tokens from all channels attend to each other in every block~\cite{bao2024channelvit,pham2025chamaevit}.
However, the cost of attention then grows quadratically with the number of channels, which can make it infeasible for images with high resolution and multiple channels.
We confirm the failure modes of early and late fusion in controlled experiments that vary the number of channels and the required cross-channel reasoning independently (Sec.~\ref{sec:where_to_fuse}).

We propose multichannel DINO (\textbf{mcDINO}), which adapts DINOv3 to multichannel images with LoRA~\cite{hu2022lora} and \textbf{mid fusion}~\cite{nagrani2021attention,feichtenhofer2016convolutional}.
The first $k$ blocks process each channel separately, which a fusion module then merges into a single token sequence that is processed by the remaining blocks.
The channels are thus compressed only after individual feature extraction, and the later blocks can still model relationships between them.
Since only the first $k$ blocks run per channel, mcDINO also needs less computation than late and continuous fusion models.

We evaluate mcDINO on $16$ benchmarks in \textit{radiology}, \textit{microscopy} and \textit{remote sensing}, covering 2D and 3D images with 2 to 14 channels and pixel sizes from 0.08\,\textmu m to 15\,m.
With the same backbone and without domain-specific pretraining, mcDINO is best or within one point of the best specialized model on 14 of the 16 benchmarks (Fig.~\ref{fig:teaser}c).
On BigEarthNet and So2Sat, models pretrained on Sentinel-2, the sensor these benchmarks use, stay ahead.
It also beats task-specific models on the hidden test sets of the PI-CAI and MAMA-MIA challenges~\cite{saha2024artificial,garrucho2026mama}, evaluated by the organizers.
In H\&E histopathology, by contrast, where one stain is standard and pretraining corpora reach millions of slides, pathology foundation models stay ahead (Sec.~\ref{sec:histopathology}).
Across the four fields, the gap between mcDINO and domain-specific models follows the size of the domain's pretraining corpus (Sec.~\ref{sec:summary}).
Thus, wherever channel configurations vary, mcDINO offers a single simple adaptation recipe that alleviates the need to design a new model for each field and dataset.

\paragraph{Contributions.}
\begin{itemize}
\item We revisit the need for domain-specific pretraining across four scientific imaging fields and 18 benchmarks. On 14 of 16 multichannel benchmarks, a single natural-image backbone matches, exceeds or comes within one point of the strongest specialized model.
\item We introduce mcDINO, a lightweight mid-fusion architecture that adapts pretrained RGB vision transformers to multichannel scientific images.
\item Through controlled experiments, we identify the complementary failure modes of early and late fusion and show how mid fusion addresses both.
\item We investigate when domain-specific pretraining remains advantageous, identifying pretraining scale and channel consistency as two potentially important factors.
\item We show that channel representations are most aligned at intermediate network depths, providing a label-free starting point for selecting the fusion depth.
\end{itemize}
To facilitate the use of foundation models in scientific imaging, we release \texttt{mcdino}, a Python package that is plug-and-play and self-configures on any dataset: \url{https://github.com/virdx/mcdino}.
\section{Related Work}
\label{sec:related}

We review models for multichannel scientific images along the choices raised in Sec.~\ref{sec:intro}:
how the model is initialized, and where in the backbone the channels are fused.
We treat radiology, microscopy and remote sensing together, since all three face the same challenges.

\paragraph{Model initialization.}
Models for multichannel scientific images can be trained from scratch, pretrained on domain-specific data, or initialized from a natural-image foundation model.
In radiology tasks, most models descend from the U-Net~\cite{ronneberger2015u} and are \textbf{trained from scratch}.
Under rigorous validation, transformer and hybrid architectures rarely beat a well-configured nnU-Net~\cite{isensee2021nnu} or MedNeXt~\cite{roy2023mednext,isensee2024nnu,wald2025primus} in segmentation tasks.
Classification is usually handled by a separate network, e.g. a 3D ResNet~\cite{he2016deep,chen2019med3d}. \looseness=-1

\textbf{Domain-specific pretraining} has been explored in all three fields:
nnFoundation~\cite{harsy2026nnfoundation}, MARS~\cite{qiu2026large} and Curia~\cite{dancette2025curia} in radiology,
masked autoencoders~\cite{kraus2024masked}, SubCell~\cite{gupta2024subcell} and channel-adaptive models~\cite{chen2023chammi,delorenci2025scaling,agrawal2026chammi} in microscopy,
and any-sensor models such as Panopticon~\cite{waldmann2025panopticon} in remote sensing.
Such pretraining datasets are costly to assemble and to train on, and resulting models still need fine-tuning on each downstream task.
Their reported gains over training from scratch are often small~\cite{harsy2026nnfoundation,qiu2026large}, and their performance can be on par with ImageNet pretraining~\cite{lacoste2023geo}.

\textbf{Natural-image foundation models} such as DINOv3~\cite{simeoni2025dinov3} are increasingly applied to medical images.
Frozen DINOv3 features are competitive on many \textit{radiology} tasks~\cite{liu2025does}.
SegDINO~\cite{yang2025segdino} and DINO-Med3D~\cite{hu2026dino} adapt DINOv3 to 2D and 3D medical segmentation, and AnyMC3D~\cite{liu2026revisiting} adapts 2D foundation models to 3D classification.
Whether these backbones transfer to multichannel scientific images depends on how the channels are fused and on how the backbone is tuned.
Some methods keep the backbone frozen and train only a task head~\cite{liu2025does,yang2025segdino}, which is also how natural-image encoders are evaluated in \textit{microscopy}~\cite{agrawal2026chammi}.
Others adapt the backbone, but use a single fusion strategy without comparing alternatives~\cite{hu2026dino,liu2026revisiting}.
We show that mid fusion combined with LoRA~\cite{hu2022lora} lets a natural-image backbone be competitive with or better than both training from scratch and domain pretraining in all three fields.

\paragraph{Modality fusion.}
Fusion strategies can be grouped by the depth at which the modalities first interact.
\textbf{Early fusion}, where modalities are stacked as input channels to the patch embedding, is a common choice in radiology~\cite{mazher2026towards,qiu2026large,harsy2026nnfoundation} as well as microscopy~\cite{gupta2024subcell,moutakanni2025celldino}.
In remote sensing, ImageNet-pretrained networks are extended to multispectral input by expanding the first layer with randomly initialized weights ~\cite{lacoste2023geo}.
Early fusion is cheap, but information compression from $C$ channels into one token becomes lossy as $C$ grows.
Data fused in this fashion is also OOD for pretrained models, and challenging for the backbone when different channels are spatially misaligned.

Another architecture family, \textbf{continuous fusion}, gives each modality its own tokens, but applies cross-talk between different blocks: ChannelViT~\cite{bao2024channelvit} and related models~\cite{bourriez2024chada,kraus2024masked,pham2024dichavit,pham2025chamaevit} in microscopy and remote sensing, and MM-DINOv2~\cite{scholz2025mm} in radiology.
However, the token sequence is then $C$ times longer and the cost of attention grows quadratically with $C$, which can make it infeasible for high-resolution or 3D images with many channels.
In addition, the interaction between modalities has to be learned from scratch on each dataset.

Then there is \textbf{late fusion}, where modalities are encoded separately, their embeddings only combined after the backbone.
Bag-of-channels models in microscopy follow this design~\cite{agrawal2026chammi,delorenci2025scaling}, as does AnyMC3D~\cite{liu2026revisiting} in radiology.
Despite scaling well to large and heterogeneous datasets, late fusion requires $C$ full backbone passes per input, and struggles with low capacity for tasks that require complex reasoning across modalities.

Lastly, in \textbf{mid fusion}, modalities are processed separately through the first $k$ backbone blocks, then jointly through the remaining ones.
This combines the benefits of late, continuous and early fusion: each channel is initially processed by in-distribution pretrained blocks, and then enriched with cross-modality information, at a reduced computational budget.
In video classification, the multimodal bottleneck transformer~\cite{nagrani2021attention} fuses audio and video streams through a few shared tokens.
In brain tumor segmentation, CNNs that encode each MR sequence with its own encoder and fuse the features before a shared decoder follow the same pattern~\cite{havaei2016hemis,dorent2019uhved,ding2021rfnet}, but they train separate sequence-specific encoders from scratch. mcDINO instead fuses \emph{inside} a single RGB foundation model with shared weights: because scientific channels are spatially aligned, a linear layer can collapse the $C$ co-located tokens of each patch into one, so the remaining ViT blocks run only once.

\begin{figure}[t]
  \centering
  \includegraphics[width=\linewidth]{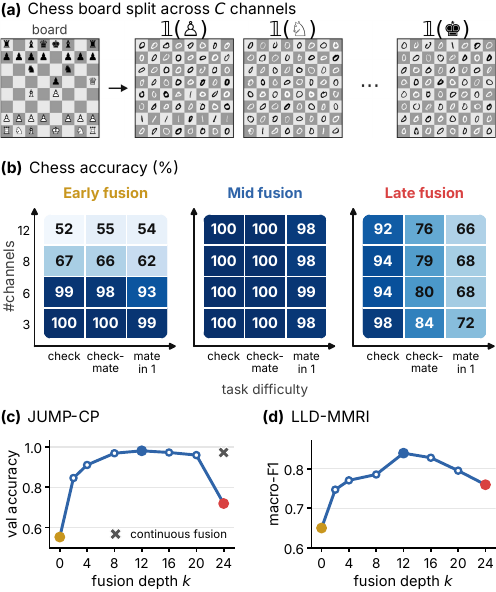}
  \caption{\textbf{Early and late fusion fail along different axes; mid fusion is robust in all regimes.}
  (a)~We split each chess board into $C$ channels, each holding a group of piece types;
  for $C{=}12$, every channel is a binary \emph{bitboard} of one piece type (3 of 12 shown).
  (b)~Chess accuracy (\%) of early, mid and late fusion with ViT-B/16 ($L{=}12$): early fusion
  degrades as the number of channels grows, late fusion as the task requires more
  cross-channel reasoning.
  (c,d)~Performance against fusion depth with ViT-L/16 ($L{=}24$) on two 8-channel datasets: JUMP-CP (cell microscopy) and LLD-MMRI (liver MRI). Yellow: early fusion; red: late fusion; filled blue: best depth.
  The cross in (c) marks continuous fusion.}
  \label{fig:where_to_fuse}
\end{figure}

\section{Isolating Fusion Failure Modes}\label{sec:where_to_fuse}

In Sec.~\ref{sec:intro} we identified two possible failure modes when using foundation models trained on natural images for multichannel data:
a compression bottleneck for early fusion, as well as the lack of cross-channel reasoning in late fusion. To study these in detail, we design a benchmark that enables variation of the number of input channels and the required cross-channel reasoning \textit{independently}.

In particular, we create a dataset from chess positions in the Lichess puzzle database~\cite{lichess_puzzles}.
We divide the 12 piece types into $C$ groups and use Bitboard~\cite{slate1977chess} inspired encodings to create one input channel per group.
In each channel, every square shows an integer\footnote{Each integer is rendered as a random MNIST digit rather than a print font. In the latter case, a single pixel would identify the piece type, and the linear patch embedding could compress all channels naively without loss.} that indicates which of the group's piece types stands on it, or 0 if none does (Fig.~\ref{fig:where_to_fuse}a).
To vary the number of channels, we split the same chess boards over $C\in\{3,6,8,12\}$ channels.
At $C{=}12$, this matches the board encoding of AlphaZero~\cite{silver2018general}, one binary $8{\times}8$ map per piece type.
Next, to vary the required cross-channel reasoning, we design three binary classification tasks (labeled by the Stockfish chess engine~\cite{stockfish}): is one of the two sides
(a) in check (depends on the king and one attacker),
(b) in checkmate (depends furthermore on the king's escape squares),
(c) or has a mate in one (depends on all possible moves).
We adapt DINOv3 ViT-B/16 with LoRA, with the same recipe for all fusion depths.

As seen in Fig.~\ref{fig:where_to_fuse}b, we observe both expected failure modes.
As $C$ grows, early fusion degrades (to near chance at $C{=}12$), although the input position is unchanged.
The patch embedding layer of early fusion merges all channels and compresses information before any pretrained block sees them.
On the other hand, late fusion performance degrades as the required cross-channel reasoning grows, already at $C{=}3$.
Mid fusion does not suffer from either performance drop, staying close to perfect in every setting.

\vspace{-10pt}

\paragraph{Real data.}
Depth sweeps with DINOv3 ViT-L/16 ($L{=}24$) on two 8-channel scientific imaging datasets, JUMP-CP~\cite{chandrasekaran2024three} (microscopy) and LLD-MMRI~\cite{lou2025sdr} (liver MRI), show the same pattern as chess:
intermediate depths around $L/2$ perform best (Fig.~\ref{fig:where_to_fuse}c,d).
On JUMP-CP, letting the channel streams attend to each other after every block, which we call continuous fusion, brings late fusion close to mid fusion,
confirming missing interaction as its weakness, but it is about four times slower to train than mid fusion and needs twice the memory (App.~\ref{app:mic}).
Mid fusion thus avoids both failure modes at lower cost than late fusion.
\section{mcDINO: Multichannel DINO}
\label{sec:method}
\suppressfloats[t]
\providecommand{\mctodo}[1]{\textcolor{red}{[TODO: #1]}}

\definecolor{radcol}{HTML}{2E6DA4}
\definecolor{miccol}{HTML}{2F8F46}
\definecolor{rscol}{HTML}{C0712B}
\definecolor{histcol}{HTML}{9B4F96}
\providecommand{\fieldrow}[3]{\multicolumn{6}{@{}l}{\textcolor{#1}{\textbf{#2}}\ \ {\scriptsize\color{gray}#3}}\\[1pt]}
\providecommand{\taskcls}{\textcolor{gray}{\textsf{cls}}}
\providecommand{\taskseg}{\textcolor{orange!80!black}{\textsf{seg}}}
\begin{table*}[ht]
\centering
\footnotesize
\setlength{\tabcolsep}{3pt}
\begin{tabular*}{\textwidth}{@{\extracolsep{\fill}}l r@{\extracolsep{0pt}\hspace{4pt}}l@{\extracolsep{\fill}\hspace{\tabcolsep}}l r l l l@{}}
\toprule
Dataset & \multicolumn{2}{l}{$C$ (channels)} & Pixel / voxel size & Samples & Task & Target (classes) & Metric \\
\midrule
\fieldrow{radcol}{Radiology}{3D MRI and PET/CT}
PI-CAI~\cite{saha2024artificial} & \textbf{3} & T2w, ADC, high-$b$ DWI & 0.5\,$\times$\,0.5\,$\times$\,3.0\,mm & 1{,}500 & \taskcls & prostate cancer (2) & AUROC \\
ODELIA~\cite{muller2025european} & \textbf{3} & DCE phases & 0.7\,$\times$\,0.7\,$\times$\,1.5\,mm & 511 & \taskcls & breast lesion (3) & score$^a$ \\
LLD-MMRI~\cite{lou2025sdr} & \textbf{8} & T1 phases, T2, DWI, in/out-phase & 0.75\,$\times$\,0.75\,$\times$\,3.0\,mm & 498 & \taskcls & liver lesion type (7) & macro-F1 \\
BraTS 2023~\cite{baid2021brats} & \textbf{4} & T1, T1Gd, T2, FLAIR & 1.0\,$\times$\,1.0\,$\times$\,1.0\,mm & 1{,}251 & \taskseg & brain tumor (3) & Dice \\
MAMA-MIA~\cite{garrucho2026mama} & \textbf{3} & DCE phases & 0.7\,$\times$\,0.7\,$\times$\,2.0\,mm & 1{,}506 & \taskseg & breast tumor (1) & Dice \\
autoPET~\cite{gatidis2022whole,jeblick2026whole} & \textbf{2} & CT, PET & 2.7\,$\times$\,2.7\,$\times$\,3.0\,mm & 1{,}038 & \taskseg & tumor lesions (1) & Dice \\
\midrule
\fieldrow{miccol}{Microscopy}{2D single-cell images}
HPAv23~\cite{thul2017subcellular,gupta2024subcell} & \textbf{4} & microtubules, ER, nucleus, protein & 0.08\,$\times$\,0.08\,\textmu m$^b$ & 1.1M & \taskcls & localization (19, multi-label) & macro AP \\
CellPHIE~\cite{kang2025cellfie,agrawal2026chammi} & \textbf{14} & 4 dyes, 10 protein markers & $\sim 0.3\times 0.3$\,\textmu m & 57k & \taskcls & gene knock-down (19 vs.\ control) & AUROC$^c$ \\
JUMP-CP~\cite{chandrasekaran2024three,bao2024channelvit} & \textbf{8} & 5 fluorescence, 3 brightfield & 0.6\,$\times$\,0.6\,\textmu m & 229k & \taskcls & perturbation (161) & accuracy \\
CHAMMI~\cite{chen2023chammi} & \textbf{3--5} & 8 stains, per sub-dataset & varies$^d$ & 220k & \taskcls & phenotype (14)$^e$ & macro-F1$^f$ \\
\midrule
\fieldrow{rscol}{Remote sensing}{2D multispectral}
BigEarthNet~\cite{sumbul2019bigearthnet,lacoste2023geo} & \textbf{12} & Sentinel-2 bands & 10\,$\times$\,10\,m & 22k & \taskcls & land cover (43, multi-label) & micro-F1 \\
So2Sat~\cite{zhu2020so2sat,lacoste2023geo} & \textbf{10} & Sentinel-2 bands & 10\,$\times$\,10\,m & 22k & \taskcls & local climate zone (17) & accuracy \\
ForestNet~\cite{irvin2020forestnet,lacoste2023geo} & \textbf{6} & Landsat-8 bands & 15\,$\times$\,15\,m & 8.4k & \taskcls & deforestation driver (12) & accuracy \\
EuroSAT~\cite{helber2019eurosat,lacoste2023geo} & \textbf{13} & Sentinel-2 bands & 10\,$\times$\,10\,m & 4k & \taskcls & land use (10) & accuracy \\
Cashew Plantation~\cite{lacoste2023geo} & \textbf{12} & Sentinel-2 bands & 10\,$\times$\,10\,m & 1.8k & \taskseg & cashew plantation (7) & mIoU \\
SA Crop Type~\cite{lacoste2023geo} & \textbf{12} & Sentinel-2 bands & 10\,$\times$\,10\,m & 5k & \taskseg & crop type (10) & mIoU \\
\midrule
\fieldrow{histcol}{Histopathology}{H\&E whole-slide images, boundary case}
PANDA~\cite{bulten2022panda,kaiko2024eva} & \textbf{3} & RGB (H\&E) & 0.5\,$\times$\,0.5\,\textmu m & 1{,}902 & \taskcls & ISUP grade (6) & bal.\ acc. \\
CAMELYON16~\cite{bejnordi2017camelyon16,kaiko2024eva} & \textbf{3} & RGB (H\&E) & 0.25\,$\times$\,0.25\,\textmu m & 399 & \taskcls & lymph-node metastasis (2) & bal.\ acc. \\
\bottomrule
\end{tabular*}
\caption{\textbf{Benchmarks.} $C$: number of channels. Samples: cases, cells or image patches.
\taskcls: classification, \taskseg: segmentation. Voxel sizes are medians.
$^a$Mean of AUROC, specificity at 90\% sensitivity and sensitivity at 90\% specificity.
$^b$At acquisition.
$^c$Mean AUROC over genes, knock-down vs.\ non-targeting control.
$^d$Three sub-datasets (WTC-11, HPA, Cell Painting) from different microscopes.
$^e$Cell state (WTC-11), protein localization (HPA) and compound (Cell Painting); 6, 4 and 4 training classes; the test tasks add unseen classes.
$^f$Of a cosine 1-NN classifier, averaged over the out-of-distribution tasks (CHAMMI score).}
\label{tab:datasets}
\end{table*}

mcDINO adapts a pretrained RGB vision transformer to images with variable channels.
We keep it deliberately simple and derive each component from three requirements:
(1) Each channel enters the backbone in-distribution as a grayscale image (early fusion violates this).
(2) The channels interact inside the backbone (late fusion violates this).
(3) One recipe works for any number of channels, 2D and 3D images, and tasks (classification and segmentation).
Mid fusion (Sec.~\ref{sec:mid_fusion}) follows from (1) and (2).
The low-rank adaptation recipe and the standard task heads (Sec.~\ref{sec:training}) follow from (3).

\begin{figure}[t]
  \centering
  \includegraphics[width=\linewidth]{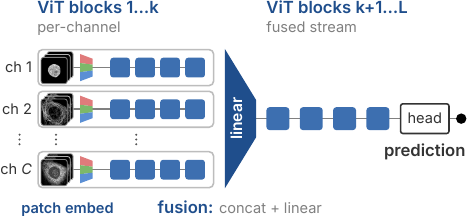}
  \caption{\textbf{mcDINO.}
  Each channel passes through the first $k$ blocks of the pretrained backbone individually, with weights shared across channels.
  A fusion layer merges the resulting features, which the remaining $L-k$ blocks process jointly.}
  \label{fig:method}
\end{figure}

\subsection{Mid fusion}
\label{sec:mid_fusion}
A pretrained ViT maps an RGB image $x$ to $f(x)=B_L\circ\dots\circ B_1\circ E\,(x)$, with patch embedding $E$ and transformer blocks $B_1,\dots,B_L$.
A multichannel image has channels $x_1,\dots,x_C$.
We repeat each channel three times to obtain a grayscale RGB image $\tilde x_c$, so that the pretrained patch embedding can be used as is.
Let $z_c=B_{1:k}(E(\tilde x_c))$ denote the token sequence of channel $c$ after block $k$, where $B_{i:j}=B_j\circ\dots\circ B_i$.
mcDINO with fusion depth $k$ is
\begin{equation}
  f_k(x_1,\dots,x_C) = B_{k+1:L}\big(F_W(z_1,\dots,z_C)\big).
  \label{eq:fk}
\end{equation}
The first $k$ blocks process each channel separately, with weights shared across channels.
The fusion layer $F_W$ then merges them into one token sequence, and the remaining blocks process it jointly.
This gives two design choices:
(1) where to fuse (fusion depth $k$), and
(2) how to fuse (fusion layer $F_W$).
We discuss both next.

\paragraph{Where to fuse.}
Eq.~\eqref{eq:fk} defines a family of models indexed by the fusion depth $k$.
$k{=}0$ gives early fusion and $k{=}L$ gives late fusion.
In EF, whenever $C\not=3$, we found replacing the pretrained patch embedding with a randomly initialized $C$-channel one to work best, similar to~\cite{lacoste2023geo}.
We fuse in the middle of the backbone, at $k{=}L/2$, on all benchmarks: $k{=}12$ for ViT-L.
Only the first $k$ blocks run once per channel, so mcDINO needs $L+k(C-1)$ block evaluations, compared with $CL$ for late fusion.
Furthermore, as shown in Sec.~\ref{sec:where_to_fuse}, intermediate depths avoid failure modes of early and late fusion in our controlled chess study and perform best in the depth sweeps on real data.
Sec.~\ref{sec:alignment} additionally shows that this depth is also close to where the channel representations of the frozen backbone are most aligned, which gives a label-free check of the fusion depth for new data.

\paragraph{How to fuse.}
Let $z_{c,p}\in\mathbb{R}^D$ be the token of channel $c$ at position $p$. %
As in~\cite{feichtenhofer2016convolutional,agrawal2026chammi}, $F_W$ concatenates the $C$ tokens at each position and linearly projects them to dimension $D$, $F_W(z_1,\dots,z_C)_p = W[\,z_{1,p};\dots;z_{C,p}\,]$.
The same $W\in\mathbb{R}^{D\times CD}$ is applied at all positions.
We initialize $W_0=\frac{1}{C}[\,I_D,\dots,I_D\,]$, so $F_W$ starts as the mean over channels. \looseness=-1

\subsection{Adaptation and task heads}
\label{sec:training}
\paragraph{Adaptation.}
We keep the pretrained weights fixed and train rank-8 LoRA adapters~\cite{hu2022lora} in all blocks, together with $W$ and the task head.
The adapters in blocks $1,\dots,k$ are shared across channels.
For ViT-L, the adapters (3.1M) and $W$ add 6.3M to 17.8M trainable parameters for $C{=}3$ to 14, which is 2--6\% of the backbone.

\vspace{-10pt}
\paragraph{Task heads.}
The heads follow standard designs.
For \textbf{classification}, we apply a linear layer to the class token.
For 3D images in radiology, we process each slice as a 2D image and combine the slice class tokens with attention pooling~\cite{ilse2018attention}, as in AnyMC3D~\cite{liu2026revisiting}.
For \textbf{segmentation}, we follow the official DINOv3~\cite{simeoni2025dinov3} recipe for depth prediction:
we use a convolutional decoder to upsample the final patch tokens, and since $16{\times}16$ patches are too coarse for fine boundaries,
we use a lightweight convolutional encoder branch that adds spatial detail at each resolution~\cite{chen2022vision}.

\section{Experiments}
\label{sec:exps}
\providecommand{\mctodo}[1]{\textcolor{red}{[TODO: #1]}}

We evaluate mcDINO on sixteen multichannel benchmarks from three fields: six in \textit{radiology}, four in \textit{microscopy} and six in \textit{remote sensing}.
As a boundary case, we add two benchmarks from H\&E \textit{histopathology}, a field with one fixed RGB channel set and pretraining corpora of millions of slides. 
For each dataset, we conduct experiments to answer two main questions:
\begin{enumerate}
    \item \textbf{Model Initialization:} can a backbone pretrained on \textit{natural} images match or outperform domain-specific pretrained, and specialized from scratch trained models?
    \item \textbf{Modality Fusion:} Given backbone and adaptation strategy, how does mid fusion compare to early and late fusion?\looseness=-1
\end{enumerate}
We present results per field in Sec.~\ref{sec:exps_radiology}--\ref{sec:histopathology}, relate the gap to domain-specific models to the size of their pretraining corpora in Sec.~\ref{sec:summary}, and analyze fusion depth in Sec.~\ref{sec:alignment}. As detailed in Table \ref{tab:datasets}, our benchmarks span a wide range of scientific imaging: classification and segmentation, 2D and 3D inputs, 3 to 14 channels, and pixel sizes across eight orders of magnitude, from 0.08\,\textmu m in microscopy to 15\,m in remote sensing.
Despite the diversity in datasets and tasks, we employ a single mcDINO recipe across the board, with the same LVD-1689M pre-trained backbone and LoRA setting ($r=8,\alpha=16$). We train with Muon~\cite{jordan2024muon} on LoRA weights and AdamW~\cite{loshchilov2019decoupled} on all other parameters, both with $lr=5{\times}10^{-4}$, on one NVIDIA RTX PRO 6000 GPU.

\subsection{Radiology}
\label{sec:exps_radiology}

\subsubsection{Datasets}
We use six public benchmarks, five in MRI and one in PET/CT (Tab.~\ref{tab:datasets}).
Three classification: detecting  prostate cancer in PI-CAI~\cite{saha2024artificial},
classifying breasts as normal, benign or malignant in ODELIA~\cite{muller2025european},
and classifying focal liver lesions into seven types in LLD-MMRI~\cite{lou2025sdr}. And three segmentation: brain glioma sub-regions in BraTS 2023~\cite{baid2021brats},
the primary breast tumor in MAMA-MIA~\cite{garrucho2026mama}, and tumor lesions in whole-body FDG and PSMA PET/CT in autoPET~\cite{gatidis2022whole,jeblick2026whole}. 
All six are international challenge datasets and among the largest public multimodal MRI or PET/CT datasets for the respective organ or body region.

\subsubsection{Baselines}

We compare mcDINO to specialized models trained from scratch, as well as domain-specific foundation models: nnFoundation~\cite{harsy2026nnfoundation}, pretrained on 2.1M radiology volumes, and MARS~\cite{qiu2026large}, a Swin transformer pretrained on 336k multi-sequence MRIs from 34 datasets. Unlike in microscopy and remote sensing, radiology foundation models are usually evaluated with full fine-tuning instead of linear probing~\cite{harsy2026nnfoundation,qiu2026large}. We follow this protocol for both tasks.

\definecolor{efcol}{HTML}{C8961E}
\definecolor{mfcol}{HTML}{2F64A8}
\definecolor{lfcol}{HTML}{D94141}
\providecommand{\initrow}[3]{\multicolumn{#1}{@{}l}{\textit{#2}\ \ {\scriptsize\color{gray}#3}}\\[1pt]}
\providecommand{\sd}[1]{{\scriptsize\color{gray}$\pm$#1}}
\providecommand{\ef}{\textcolor{efcol}{early}}
\providecommand{\mf}{\textcolor{mfcol}{mid}}
\providecommand{\lf}{\textcolor{lfcol}{late}}
\providecommand{\gain}[1]{{\scriptsize\textcolor{mfcol}{$+$#1}}}
\begin{table}[!ht]
\centering
\footnotesize
\setlength{\tabcolsep}{3pt}
\begin{tabular*}{\linewidth}{@{\extracolsep{\fill}}ll lll@{}}
\toprule
Model & Fusion & PI-CAI & ODELIA & LLD-MMRI \\
 & & {\scriptsize\color{gray}AUROC} & {\scriptsize\color{gray}score} & {\scriptsize\color{gray}macro-F1} \\
\midrule
\initrow{5}{From scratch}{}
ResNet-18~\cite{chen2019med3d} & \ef & 74.0\sd{1.8} & 52.3\sd{1.1} & 41.7\sd{2.8} \\
ConvNeXt-L~\cite{liu2022convnet} & \ef & 78.9\sd{1.6} & 82.5\sd{1.6} & 56.6\sd{3.0} \\
\midrule
\initrow{5}{Domain-specific pretraining}{full fine-tuning}
nnF CNN~\cite{harsy2026nnfoundation} & \ef & 76.9\sd{1.7} & 78.3\sd{1.6} & 58.7\sd{2.9} \\
nnF ViT~\cite{harsy2026nnfoundation} & \ef & 79.4\sd{1.6} & 84.8\sd{1.4} & 69.9\sd{2.7} \\
MARS~\cite{qiu2026large}& \ef & 76.6\sd{1.7} & 70.2\sd{1.4} & 54.3\sd{3.0} \\
\midrule
\initrow{5}{Natural-image pretraining}{frozen}
DINOv3, frozen \cite{liu2025does} & \lf & 72.5\sd{1.5} & 53.2\sd{1.2} & 69.3\sd{2.2} \\
\midrule
\initrow{5}{Natural-image pretraining}{LoRA}
DINOv3-EF & \ef & \underline{80.3}\sd{1.5} & \underline{87.7}\sd{1.4} & 68.0\sd{2.7} \\
AnyMC3D~\cite{liu2026revisiting} (DINOv3-LF) & \lf & 76.4\sd{1.4} & 86.6\sd{1.7} & \underline{79.9}\sd{2.8} \\

\textbf{mcDINO} (ours) & \mf & \textbf{85.6}\sd{1.3} & \textbf{89.7}\sd{1.3} & \textbf{87.4}\sd{2.1} \\
\bottomrule
\end{tabular*}
\caption{\textbf{Radiology classification.} mean $\pm$ s.d.\ of 2{,}000 case-level bootstrap resamples, stratified by fold (App.~\ref{app:rad}).}
\label{tab:rad_cls}
\end{table}

\begin{table}[!ht]
\centering
\footnotesize
\setlength{\tabcolsep}{3.2pt}
\begin{tabular*}{\linewidth}{@{\extracolsep{\fill}}ll lll@{}}
\toprule
Model & Fusion & BraTS 2023 & MAMA-MIA & autoPET \\
 & & {\scriptsize\color{gray}lesion Dice} & {\scriptsize\color{gray}Dice} & {\scriptsize\color{gray}Dice} \\
\midrule
\initrow{5}{From scratch}{}
\begin{tabular}[t]{@{}l@{}}nnU-Net~\cite{isensee2024nnu}\\(ResEnc-L)\end{tabular} & \ef & 84.3\sd{1.5} & 81.3\sd{0.5} & 61.8\sd{2.4} \\
MedNeXt-L~\cite{roy2023mednext} & \ef & \textbf{85.5}\sd{0.3} & 81.8\sd{1.1} & 63.0\sd{1.3} \\
UNETR++~\cite{shaker2024unetr} & \ef & 82.1\sd{1.9} & 80.4\sd{1.7} & 61.4\sd{3.0} \\
\midrule
\initrow{5}{Domain-specific pretraining}{full fine-tuning}
MARS~\cite{qiu2026large} & \ef & 82.8\sd{0.5} & \textbf{82.2}\sd{1.3} & 63.2\sd{1.8} \\
nnF CNN~\cite{harsy2026nnfoundation} & \ef & 82.7\sd{1.4} & 81.6\sd{1.0} & \underline{63.6}\sd{2.0} \\
nnF ViT~\cite{harsy2026nnfoundation} & \ef & 80.6\sd{0.8} & 81.9\sd{1.7} & -- \\
\midrule
\initrow{5}{Natural-image pretraining}{frozen}
DinoUNet~\cite{li2026dino} & \ef & 63.3\sd{1.1} & 76.1\sd{1.2} & 52.9\sd{2.8} \\ %
\midrule
\initrow{5}{Natural-image pretraining}{LoRA}
DINOv3-EF & \ef & \underline{85.2}\sd{1.4} & 81.9\sd{1.2} & 62.9\sd{2.2} \\
\textbf{mcDINO} (ours) & \mf & \textbf{85.5}\sd{1.0} & \textbf{82.2}\sd{0.9} & \textbf{64.5}\sd{2.6} \\
\bottomrule
\end{tabular*}
\caption{\textbf{Radiology segmentation.} Dice$\times$100, mean $\pm$ s.d.\ over three
cross-validation folds. BraTS: lesion-wise Dice, averaged over the three tumor regions. autoPET: Dice of the tumor lesions.}
\label{tab:rad_seg}
\end{table}

\subsubsection{Results} Our experiments suggest the following:
\begin{enumerate}
    \item Regarding \textbf{initialization}, the usefulness of in-domain pretraining for radiology appears rather limited.
    \begin{enumerate}
        \item In classification (Table~\ref{tab:rad_cls}), the nnFoundation ViT is ahead of the from scratch models, but DINOv3 adapts better still: even with EF, it outperforms nnF on PI-CAI and ODELIA and is within 2 points on LLD-MMRI, and with MF it is ahead on all three datasets. 
        \item In segmentation (Table~\ref{tab:rad_seg}), radiology foundation models are closely matched or beaten by well tuned convolutional models trained from scratch. This comes as no surprise, as nnU-Net and MedNeXt models have been shown to be notoriously hard to beat \cite{isensee2024nnu,wald2025primus}. Yet, mcDINO matches the best model on BraTS and MAMA-MIA and leads on autoPET, despite being pretrained only on natural images. \looseness=-1
    \end{enumerate}
      \item On the \textbf{fusion axis}, mcDINO outperforms DINOv3 early and late fusion on every dataset. 
        \begin{enumerate}
            \item  The gain of MF is particularly large for LLD-MMRI, where $C=8$. A fusion-depth sweep (Fig.~\ref{fig:where_to_fuse}d) shows that performance rises from EF to a peak at $k{=}12$ and falls towards LF, suggesting that the former is information bottlenecked and the latter lacks cross-channel interaction.
             \item In segmentation, the gain over early fusion is smaller, in line with the small differences among the best segmentation models.
        \end{enumerate}
\end{enumerate}
Importantly, mcDINO is first or tied for first in both classification and segmentation.
For the domain-specific baselines, in contrast, the best model is task dependent: nnF's ViT leads its CNN in classification, while its CNN leads in segmentation. Yet, having a different backbone per tasks complicates multi-task training. This matters in practice, since clinical datasets often provide labels at both levels: e.g. PI-CAI has patient-level diagnoses \textit{and} voxel-level lesion masks.
\begin{table}[h]
\centering
\footnotesize
\setlength{\tabcolsep}{6pt}
\begin{tabular*}{\linewidth}{@{\extracolsep{\fill}}l ccc@{}}
\toprule
\initrow{4}{PI-CAI}{hidden eval set, 100 cases, 508 teams}
Model & Score $\uparrow$ & AUROC $\uparrow$ & AP $\uparrow$ \\
\midrule
nnU-Net + zonal masks~\cite{karagoz2023prostate} & 81.0 & 88.8 & \underline{73.2} \\
nnU-Net + nnDetection~\cite{saha2024artificial} & 81.3 & \underline{93.0} & 69.6 \\
UMamba-MTL~\cite{larsen2025prostate} & \underline{82.3} & 91.7 & 72.8 \\
mcDINO (ours) & \textbf{85.4} & \textbf{93.5} & \textbf{77.4} \\
\midrule[\heavyrulewidth]
\initrow{4}{MAMA-MIA}{hidden test set, 516 cases, 28 teams}
Model & Final $\uparrow$ & Perf.\ $\uparrow$ & Fairness $\uparrow$ \\ %
\midrule
FairMedSeg~\cite{poeta2025divergence} & 86.8 & 78.2 & \underline{95.3} \\ %
ResEnc nnU-Net, 3 phases~\cite{awwad2025can} & 87.8 & 80.8 & 94.8 \\ %
ResEnc nnU-Net + MAE~\cite{kachele2025tackling} & \underline{88.6} & \underline{81.9} & \underline{95.3} \\ %
mcDINO (ours) & \textbf{88.9} & \textbf{82.3} & \textbf{95.4} \\ %
\bottomrule
\end{tabular*}
\caption{\textbf{Radiology hidden eval sets}, scored by the organizers.
PI-CAI score: mean of patient AUROC and lesion AP.
MAMA-MIA final: mean of performance (Dice \& Hausdorff) and fairness.}
\label{tab:rad_challenge}
\end{table}

\subsubsection{Hidden Evaluation Sets}
To substantiate our findings, we ran two independent benchmarks of mcDINO. In particular, the organizers of PI-CAI~\cite{saha2024artificial} and MAMA-MIA~\cite{garrucho2026mama} evaluated our model in a Docker container on private test sets. Tab.~\ref{tab:rad_challenge} compares mcDINO with the best published entries. On both challenges, it leads in the overall score and in both of its components. Notably, these baselines were engineered by dedicated teams for a single task over the months of each challenge, \eg with prostate zonal anatomy~\cite{larsen2025prostate} or pretraining on thousands of breast DCE-MRI volumes~\cite{kachele2025tackling}. mcDINO, in contrast, uses the same backbone and recipe as on every other benchmark in this paper.

\subsection{Microscopy imaging}
\label{sec:microscopy}

\subsubsection{Datasets}
We report results on four single-cell benchmarks: HPAv23 and CellPHIE are part of the recent CHAMMI-75 benchmark suite~\cite{agrawal2026chammi}. JUMP-CP is a standard test for multichannel ViTs~\cite{bao2024channelvit,pham2024dichavit,pham2025chamaevit}. They differ in channels, tasks, and scale as detailed in Table \ref{tab:datasets}.
CHAMMI~\cite{chen2023chammi} combines three sub-datasets with 3, 4 and 5 channels (WTC-11, HPA and Cell Painting), so one model has to serve several channel configurations.
It scores a cosine 1-nearest-neighbour classifier on out-of-distribution tasks, \eg new cell lines and new plates.

\subsubsection{Baselines} 
We compare against classic channel-adaptive ViTs  
(ChannelViT~\cite{bao2024channelvit}, DiChaViT~\cite{pham2024dichavit}, ChA-MAEViT~\cite{pham2025chamaevit})
and encoders pretrained on microscopy images, \eg OpenPhenom~\cite{kraus2024masked},
Cell-DINO~\cite{moutakanni2025celldino}, MorphEm~\cite{agrawal2026chammi} and
Channel-adaptive DINO~\cite{delorenci2025scaling}.
To separate the effect of pretraining from that of adaptation, we also adapt the two strongest,
MorphEm and Channel-adaptive DINO, with our LoRA recipe.
On CHAMMI, we further compare with the best published result, an ImageNet-pretrained ConvNeXt-T fine-tuned with additional training techniques~\cite{chen2023chammi}.
There, we train one mcDINO for all three sub-datasets: a channel embedding over the eight stains is shared, the fusion projection and the classifier are per sub-dataset (App.~\ref{app:mic}).

\definecolor{contcol}{HTML}{A98BD6}
\providecommand{\cont}{\textcolor{contcol}{cont}}
\providecommand{\bb}[1]{{\scriptsize\color{gray}#1}}
\begin{table}[!ht]
\centering
\footnotesize
\setlength{\tabcolsep}{3.5pt}
\begin{tabular*}{\linewidth}{@{\extracolsep{\fill}}ll lll@{}}
\toprule
Model & Fusion & HPAv23 & CellPHIE & JUMP-CP \\
& & {\scriptsize\color{gray}macro AP} & {\scriptsize\color{gray}AUC} & {\scriptsize\color{gray}accuracy} \\
\midrule
\initrow{5}{From scratch}{}
DiChaViT \bb{S}~\cite{pham2024dichavit} & \cont & 47.1\sd{0.8} & 75.3\sd{1.1} & 69.2$^\dagger$ \\
ChannelViT \bb{S}~\cite{bao2024channelvit} & \cont & 49.2\sd{0.9} & 77.5\sd{1.0} & 67.5$^\dagger$ \\
ChA-MAEViT \bb{S}~\cite{pham2025chamaevit} & \cont & 62.0\sd{1.2} & \textbf{90.4}\sd{0.9} & 90.7$^\dagger$ \\
ChA-MAEViT \bb{B}~\cite{pham2025chamaevit} & \cont & 61.6\sd{1.3} & 90.1\sd{0.8} & \underline{92.2}$^\dagger$ \\
\midrule
\initrow{5}{Domain-specific pretraining}{linear probe}
ChannelViT \bb{S}~\cite{bao2024channelvit} & \cont & 37.5$^\dagger$ & 67.9$^\dagger$ & n/a \\
OpenPhenom \bb{S}~\cite{kraus2024masked} & \cont & 49.1$^\dagger$ & 77.6$^\dagger$ & 23.7\sd{3.4} \\
ChA-MAEViT \bb{S}~\cite{pham2025chamaevit} & \cont & 56.9$^\dagger$ & 76.1$^\dagger$ & n/a \\
Cell-DINO \bb{L}~\cite{moutakanni2025celldino} & \ef & 68.8\sd{0.6} & n/a & n/a \\
MorphEm \bb{S}~\cite{agrawal2026chammi} & \lf & 58.9$^\dagger$ & 79.1$^\dagger$ & 26.9\sd{2.7} \\
Channel-adapt.\ DINO \bb{L}~\cite{delorenci2025scaling} & \lf & 58.8\sd{1.0} & 81.1\sd{0.8} & 34.6\sd{3.1} \\
\midrule
\initrow{5}{Domain-specific pretraining}{LoRA}
MorphEm \bb{S}~\cite{agrawal2026chammi} & \lf & 65.7\sd{0.1} & 86.0\sd{0.5} & 45.8\sd{0.2} \\
Channel-adapt.\ DINO \bb{L}~\cite{delorenci2025scaling} & \lf & 63.1\sd{0.3} & 86.7\sd{0.1} & 59.0\sd{0.3} \\
\midrule
\initrow{5}{Natural-image pretraining}{linear probe}
DINOv3 \bb{L}~\cite{simeoni2025dinov3} & \lf & 54.5\sd{1.2} & 71.9\sd{1.0} & 19.4\sd{2.8} \\
\midrule
\initrow{5}{Natural-image pretraining}{LoRA}
DINOv3-EF \bb{L} & \ef & 71.2\sd{0.2} & 84.2\sd{0.1} & 27.1 \sd{0.4}\\
DINOv3-LF \bb{L} & \lf & 70.8\sd{0.1} & 86.5\sd{0.5} & 65.8\sd{1.8} \\
DINOv3-CF \bb{L} & \cont & \underline{72.2}\sd{0.7} & 89.5\sd{0.4} & 89.2\sd{0.3} \\
mcDINO \bb{S} (ours) & \mf & 69.4\sd{0.8} & 89.9\sd{0.5} & 91.3\sd{0.3} \\
\textbf{mcDINO} \bb{L} (ours) & \mf & \textbf{73.0}\sd{0.2} & \underline{90.3}\sd{0.2} & \textbf{93.5}\sd{0.2} \\
\bottomrule
\end{tabular*}
\caption{\textbf{Microscopy, fixed channel sets.} Test scores on HPAv23, CellPHIE and JUMP-CP, each with one channel set (4, 14 and 8 channels); $\pm$ denotes the
standard deviation over seeds where available. Entries marked n/a could not be evaluated because the model requires a fixed channel set or
its weights are not released.
$^\dagger$ As published.
CHAMMI, where one model serves three channel sets, is in Tab.~\ref{tab:chammi}.}
\label{tab:microscopy}
\end{table}

\subsubsection{Results}
Tab.~\ref{tab:microscopy} suggests the following conclusions:
\begin{enumerate}
    \item Regarding \textbf{initialization}, microscopy pretraining helps less than natural-image pretraining.
    \begin{enumerate}
        \item Adapting MorphEm and Channel-adaptive DINO with LoRA improves over their frozen probes. Yet, with the same fusion recipe, DINOv3-LF matches or outperforms them on all three benchmarks.
        \item mcDINO is best on HPAv23 \& JUMP-CP and on par with ChA-MAEViT on CellPHIE, without any microscopy-specific pretraining. Even mcDINO-S outperforms both adapted microscopy encoders.
    \end{enumerate}
    \item On the \textbf{fusion axis}, MF is best on all three benchmarks.
    \begin{enumerate}
        \item The gain is smallest on four-channel HPAv23 and largest on the eight-channel JUMP-CP, where EF collapses to 27\% and late fusion reaches 66\%, against 93.5\% for mcDINO. This mirrors our introductory chess experiments (Sec.~\ref{sec:where_to_fuse}).
        \item Continuous fusion recovers most of the gap, but is about four times slower to train and needs twice the memory (App.~\ref{app:mic}).
    \end{enumerate}
    \item On \textbf{CHAMMI} (Tab.~\ref{tab:chammi}), one mcDINO serves three channel configurations.
    \begin{enumerate}
        \item mcDINO matches the best published CHAMMI score (63.2 \vs 63.3), and one mcDINO per sub-dataset exceeds it (64.2).
        That result comes from an ImageNet ConvNeXt-T fine-tuned with the additional training techniques of~\cite{chen2023chammi} (TPS, SSL).
        At the size of the channel-adaptive ViTs trained from scratch, mcDINO-S (63.0) is 5.0 points ahead of the best of them (ChA-MAEViT).
        Scaling does not close this gap for training from scratch: ChannelViT-L reaches 54.4, 1.9 points above ChannelViT-S.
        \item The gain comes from WTC-11 and HPA, where mcDINO-L is at least 12.9 points ahead of every model that reports sub-scores.
        On Cell Painting, mcDINO-L (24.1) is worse than mcDINO-S (29.3, the best entry), probably because the larger model overfits.
        The Cell Painting tasks test transfer to unseen compounds and plates.
        In the training split the well position alone predicts the label, so a fine-tuned model can learn plate effects that do not transfer.
        ChannelViT-L trained from scratch shows the same effect: over training, its macro-F1 on unseen compounds falls from 22.8 to 19.2, while it rises from 60.7 to 80.9 on held-out images of the training distribution.
    \end{enumerate}
\end{enumerate}

\begin{table}[!ht]
\centering
\footnotesize
\setlength{\tabcolsep}{3.5pt}
\begin{tabular*}{\linewidth}{@{\extracolsep{\fill}}ll llll@{}}
\toprule
Model & Fusion & WTC-11 & HPA & CP & CHAMMI \\
 & & {\scriptsize\color{gray}3 ch.} & {\scriptsize\color{gray}4 ch.} & {\scriptsize\color{gray}5 ch.} & {\scriptsize\color{gray}score} \\
\midrule
\initrow{6}{From scratch}{one model for all sub-datasets}
ChAda-ViT \bb{S}~\cite{bourriez2024chada} & \cont & 67.1 & 60.7 & 24.6 & 50.8 \\
ChannelViT \bb{S}~\cite{bao2024channelvit} & \cont & 67.7 & 62.1 & 27.6 & 52.5 \\
ChannelViT \bb{L}$^\dagger$ & \cont & 72.4 & 63.2 & 27.8 & 54.4 \\
DiChaViT \bb{S}~\cite{pham2024dichavit} & \cont & 75.7 & 63.7 & \underline{29.0} & 56.1 \\
ChA-MAEViT \bb{S}~\cite{pham2025chamaevit} & \cont & -- & -- & -- & 58.0 \\
\midrule
\initrow{6}{ImageNet pre-training, fine-tuned}{ConvNeXt-T + TPS + SSL~\cite{chen2023chammi}}
HyperNet & \ef & -- & -- & -- & 63.2 \\
FixedChannels$^\ddagger$ & \ef & -- & -- & -- & \underline{63.3} \\
\midrule
\initrow{6}{Frozen}{1-NN on frozen features}
OpenPhenom \bb{S}~\cite{kraus2024masked} & \cont & -- & -- & -- & 38.2 \\
MorphEm \bb{S}~\cite{agrawal2026chammi} & \lf & -- & -- & -- & 48.8 \\
DINOv3 \bb{L} (bag of channels) & \lf & 47.2 & 42.1 & 28.6 & 39.3 \\
\midrule
\initrow{6}{Natural-image pretraining}{DINOv3 ViT/16, LoRA, one model for all sub-datasets}
\textbf{mcDINO} \bb{S} (ours)& \mf & 84.5 & 75.2 & \textbf{29.3} & 63.0  \\
\textbf{mcDINO} \bb{L} (ours) & \mf & \textbf{88.9} & \underline{76.6} & 24.1 & 63.2  \\
\quad one model per sub-dataset$^\ddagger$ & \mf & \textbf{88.9} & \textbf{77.3} & 26.2 & \textbf{64.2} \\
\bottomrule
\end{tabular*}
\caption{\textbf{Microscopy, CHAMMI}~\cite{chen2023chammi}\textbf{: one model for three channel sets.} WTC-11, HPA and Cell Painting (CP) with 3, 4 and 5 channels.
Macro-F1 of a 1-NN classifier (cosine similarity) on the out-of-distribution tasks:
WTC-11 task 2; mean of HPA tasks 2--3; mean of CP tasks 2--4. CHAMMI score = mean of the three.
Trained models use ProxyNCA++, the metric-learning loss of ChannelViT, DiChaViT and ChA-MAEViT~\cite{teh2020proxynca} (one learned proxy per class,
temperature 0.07 as in~\cite{pham2024dichavit}), in place of cross-entropy, all else unchanged; the exception is marked $^\ddagger$.
$^\dagger$Trained by us with the authors' code and CHAMMI recipe~\cite{pham2024dichavit} (60 epochs, batch 64, lr $4\cdot10^{-5}$, ProxyNCA++), ViT-L/16, fp16 mixed precision; score at the last epoch.
$^\ddagger$One model per sub-dataset (mcDINO: same recipe, cross-entropy).
Scored with the benchmark's evaluation code; single runs. Sub-scores of ChAda-ViT, ChannelViT and DiChaViT from~\cite{pham2024dichavit}
(ChA-MAEViT's re-runs give 50.8 / 52.5 / 55.4~\cite{pham2025chamaevit}); frozen baselines from~\cite{agrawal2026chammi}.}
\label{tab:chammi}
\end{table}

\subsection{Remote sensing}
\label{sec:exps_satellite}
\label{sec:satellite}

\subsubsection{Datasets}
As a third field, we use multispectral satellite images, in which each channel records one spectral band (Tab.~\ref{tab:datasets}).
We use six tasks from GEO-Bench~\cite{lacoste2023geo}, with the benchmark's own splits and metrics: four classification tasks (BigEarthNet, So2Sat, ForestNet, EuroSAT) and two segmentation tasks (Cashew Plantation, SA Crop Type), with 6 to 13 bands from Sentinel-2 or Landsat-8.

\subsubsection{Baselines}
We compare mcDINO with three models trained from scratch, a ResNet-18 and two of the
channel-adaptive ViTs introduced in Sect.~\ref{sec:microscopy} (ChannelViT~\cite{bao2024channelvit} \& ChA-MAEViT~\cite{pham2025chamaevit}), as well as with seven Earth-observation foundation models, frozen and fully fine-tuned on the same splits, as reported by~\cite{herzog2026olmoearth}.
DINOv3-EF shares the backbone, LoRA and recipe of mcDINO, but fuses all bands in the patch embedding.
mcDINO uses LoRA rank 8 as everywhere else; we also report rank 32.
Input handling and training details are in App.~\ref{app:remote}.

\providecommand{\hyb}{\ef{\scriptsize/}\cont}
\begin{table*}[!t]
\centering
\footnotesize
\setlength{\tabcolsep}{5pt}
\begin{tabular*}{\textwidth}{@{\extracolsep{\fill}}ll llllll@{}}
\toprule
Model & Fusion & BigEarthNet & So2Sat & ForestNet & EuroSAT & Cashew Plant. & SA Crop Type \\
& & {\scriptsize\color{gray}12 ch., micro-F1}
  & {\scriptsize\color{gray}10 ch., acc.}
  & {\scriptsize\color{gray}6 ch., acc.}
  & {\scriptsize\color{gray}13 ch., acc.}
  & {\scriptsize\color{gray}12 ch., mIoU}
  & {\scriptsize\color{gray}12 ch., mIoU} \\
\midrule
\initrow{8}{From scratch}{}
ResNet-18~\cite{chen2019med3d} & \ef & 68.1 & 45.2 & 50.3 & 95.0 & 75.8 & 35.8 \\
ChannelViT~\cite{bao2024channelvit} & \cont & 59.7$^\ddagger$ & 44.0 & 45.0$^\ddagger$ & 90.6$^\ddagger$ & \underline{83.5}$^\ast$ & 35.8$^\ast$ \\
ChA-MAEViT~\cite{pham2025chamaevit} & \cont & 59.8$^\ddagger$ & 46.5 & 48.4$^\ddagger$ & 89.0$^\ddagger$ & 81.7 & n/a \\
\midrule
\initrow{8}{Domain-specific pretraining}{frozen$^\P$}
Galileo \bb{B}~\cite{tseng2025galileo} & \cont & 58.3 & 55.7 & n/a & 92.8 & 28.9 & 25.3 \\
Panopticon \bb{B}~\cite{waldmann2025panopticon} & \ef & 64.9 & 60.5 & 52.3 & 95.2 & 32.7 & 27.3 \\
DINOv3-Sat \bb{L}$^\diamond$~\cite{simeoni2025dinov3} & \ef & 60.2 & 44.0 & 44.2 & 89.2 & 32.4 & 28.5 \\
OlmoEarth \bb{B}~\cite{herzog2026olmoearth} & \cont & 62.4 & \underline{67.7} & 41.9 & 94.7 & 32.3 & 28.9 \\
TerraMind \bb{L}~\cite{jakubik2025terramind} & \hyb & 63.9 & 47.4 & n/a & 90.0 & 50.4 & 31.2 \\
CROMA \bb{L}~\cite{fuller2023croma} & \ef & 59.2 & 48.2 & n/a & 85.8 & 27.0 & 30.4 \\
Prithvi-EO-2.0 \bb{H}~\cite{szwarcman2024prithvi} & \ef & 51.0 & 34.0 & 41.4 & 81.2 & 45.8 & 26.6 \\
\midrule
\initrow{8}{Domain-specific pretraining}{full fine-tuning$^\dagger$}
Galileo \bb{B}~\cite{tseng2025galileo} & \cont & 69.2 & 63.3$^\S$ & 50.2$^\|$ & 97.8 & 78.8 & 35.7 \\
Panopticon \bb{B}~\cite{waldmann2025panopticon} & \ef & 69.3 & 65.4 & 56.0 & \underline{98.2} & 79.7 & 33.4 \\
DINOv3-Sat \bb{L}$^\diamond$~\cite{simeoni2025dinov3} & \ef & 69.9 & 63.3 & 59.2 & 96.7 & 80.6 & 34.5 \\
OlmoEarth \bb{B}~\cite{herzog2026olmoearth} & \cont & \underline{72.0} & \textbf{68.6} & 51.2 & \textbf{98.7} & 79.8 & 39.6 \\
TerraMind \bb{L}~\cite{jakubik2025terramind} & \hyb & \textbf{74.0} & 65.4 & n/a & 97.8 & 81.3 & \underline{41.1} \\
CROMA \bb{L}~\cite{fuller2023croma} & \ef & 71.8 & 58.9 & n/a & 97.5 & 47.8 & 36.0 \\
Prithvi-EO-2.0 \bb{H}~\cite{szwarcman2024prithvi} & \ef & 70.6 & 64.7 & n/a & 96.8 & 81.1 & 38.8 \\
\midrule
\initrow{8}{Natural-image pretraining}{frozen$^\P$}
DINOv3 \bb{L}$^\diamond$~\cite{simeoni2025dinov3} & \ef & 55.8 & 45.3 & 46.0 & 84.0 & 24.5 & 26.1 \\
\midrule
\initrow{8}{Natural-image pretraining}{DINOv3 ViT-L/16}
DINOv3-EF & \ef & 68.0 & 54.0 & 50.4 & 93.2 & 80.5 & 38.4 \\
\textbf{mcDINO} (ours), rank 8 & \mf & 70.8\sd{0.1} & 64.6\sd{1.3} & \textbf{61.6}\sd{0.5} & 98.0\sd{0.2} & \textbf{83.6} & 40.7\sd{0.3} \\
\textbf{mcDINO} (ours), rank 32 & \mf & 71.4\sd{0.3} & 66.0\sd{1.7} & \underline{60.5}\sd{0.6} & \underline{98.2} \sd{0.4} & 83.0\sd{0.1} & \textbf{41.4}\sd{0.5} \\
\bottomrule
\end{tabular*}
\caption{\textbf{Remote sensing on GEO-Bench}~\cite{lacoste2023geo}\textbf{.}
Test micro-F1 on BigEarthNet, test accuracy on So2Sat, ForestNet \& EuroSAT (cls), test mIoU on Cashew Plantation \& SA Crop Type (seg), on the benchmark's own splits; $\pm$ is the s.d.\ over three seeds, other entries single runs. Rank: LoRA rank of mcDINO. n/a: not run, or the model does not take Landsat input.
$^\dagger$As reported by~\cite{herzog2026olmoearth}.
$^\S$As reported by~\cite{tseng2025galileo}.
$^\P$Frozen encoder with kNN (classification) or linear probe (segmentation), as reported by~\cite{herzog2026olmoearth}.
$^\ddagger$ViT-S/16, trained by us with the authors' code and recipe.
$^\ast$ViT-L/16 encoder from scratch with the mcDINO segmentation decoder, loss, optimiser and schedule.
EF/cont: bands of one sensor share a token (early), different sensors get their own tokens (cont); on Sentinel-2-only input this is EF.
$^\diamond$RGB bands only.
$^\|$Fine-tuned by us; Galileo is not pre-trained on Landsat, so the six bands are fed through the Sentinel-2 slots of matching wavelength.}
\label{tab:geobench}
\end{table*}

\subsubsection{Results}
Tab.~\ref{tab:geobench} supports the following conclusions:
\begin{enumerate}
    \item Regarding \textbf{initialization}, no Earth-observation foundation model is consistently ahead of mcDINO.
    \begin{enumerate}
        \item mcDINO, pretrained on natural images, is best on ForestNet and Cashew Plantation, ahead of the best fine-tuned Earth-observation model by 2.4 and 2.3 points. On Cashew Plantation, even ChannelViT trained from scratch outperforms all Earth-observation models.
        \item The Earth-observation models lead on the other four tasks, by 0.4 (SA Crop Type), 0.7 (EuroSAT), 3.2 (BigEarthNet) and 4.0 points (So2Sat). Since So2Sat is only $32{\times}32$ pixels, far below DINOv3's pretraining sizes, we expect natural-image features to transfer less well there.
        \item No Earth-observation model wins more than two tasks: OlmoEarth wins So2Sat and EuroSAT, TerraMind BigEarthNet and SA Crop Type. At rank 8, mcDINO wins two tasks as well, at rank 32 three (ForestNet, Cashew Plantation, SA Crop Type).
    \end{enumerate}
    \item On the \textbf{fusion axis}, mid fusion outperforms early fusion on all six tasks, with the same backbone and recipe, by 2.3 to 11.2 points. The gains are largest on So2Sat and ForestNet (10.6 and 11.2 points).
    \item The \textbf{LoRA rank} matters little. Rank 32 is ahead of rank 8 on four of six tasks, and rank 8 on the other two (ForestNet, Cashew Plantation). Every difference is at most 1.4 points, so we keep rank 8 as the default.
\end{enumerate}
Strong Earth-observation models therefore do not require pretraining a domain-specific foundation model on satellite data: adapting a natural-image model with mid fusion gets on par with them, at a fraction of the cost.

\subsection{Histopathology: the boundary case}\label{sec:histopathology}\label{sec:exps_histo}

mcDINO targets imaging with many heterogeneous channels. Routine histopathology is the \textit{opposite} case: every slide is a single RGB image of the same standardized H\&E stain, so the channel-fusion problem does not arise and mcDINO reduces to a single stream with LoRA adaptation and a slide-level MIL head.
We include it as a sanity check of our hypothesis that in-domain pretraining pays off whenever large amounts of standardized data exist in which every channel captures the same physical signal.
Histopathology meets both conditions. Hematoxylin and eosin staining is standard practice, and pretraining corpora have reached millions of slides: 58k slides for Phikon-v2~\cite{filiot2024phikonv2}, 100k for UNI~\cite{chen2024uni}, 134k for RudolfV~\cite{dippel2024rudolfv}, 171k for Prov-GigaPath~\cite{xu2024gigapath}, 500k for H-optimus-0~\cite{saillard2024hoptimus}, 1.2M from 490k cases for Atlas~\cite{alber2025atlas}, and 3.1M for Virchow2~\cite{zimmermann2024virchow2}, with encoders of 0.3 to 1.1B parameters (counts as compiled in~\cite{alber2025atlas}). Importantly, at the usual 20-40x resolution, every single of the millions of training slides themselves contains on the order of $10^4$ to $10^5$ non-overlapping training patches of size 256$\times$256 pixels (e.g., Prov-GigaPath reports $\sim$1.3B tiles from 171k slides, i.e., $\sim$7.6k tiles per slide at 20x~\cite{xu2024gigapath}).

We therefore expect pathology foundation models to outperform natural-image pretraining here, unlike in microscopy and remote sensing, where channel sets vary between datasets and pretraining data per channel configuration is scarce.

\subsubsection{Benchmarks}
We evaluate on two slide-level tasks with the small setups of eva~\cite{kaiko2024eva}, as used in the Atlas report~\cite{alber2025atlas}.
\textbf{PANDA}~\cite{bulten2022panda} grades prostate biopsies into six ISUP classes, using 952/475/475 slides with at most 200 patches of 224\,px at 0.5\,\textmu m/px each.
\textbf{CAMELYON16}~\cite{bejnordi2017camelyon16} detects breast cancer metastases in lymph nodes, using 216/54/129 slides with at most 1,000 patches at 0.25\,\textmu m/px.
Both report balanced accuracy on the test split.
The tasks differ in how the label is spread over a slide: a PANDA grade reflects most of the biopsy, whereas on a CAMELYON16 slide with a micrometastasis the median slide has only two tumour patches out of 1,000.

\subsubsection{Baselines}
We compare against frozen pathology foundation models evaluated with eva's attention-based MIL probe~\cite{ilse2018abmil}: Phikon-v2~\cite{filiot2024phikonv2}, UNI~\cite{chen2024uni}, Gigapath~\cite{xu2024gigapath}, RudolfV~\cite{dippel2024rudolfv}, Virchow2~\cite{zimmermann2024virchow2}, H-optimus-0~\cite{saillard2024hoptimus} and Atlas~\cite{alber2025atlas}.
To separate the effect of pretraining from that of adaptation, we also adapt H-optimus-0 with our LoRA recipe.
mcDINO uses the same recipe with each patch of a slide treated as one instance of the bag, and a gated-attention pooling head~\cite{ilse2018abmil} turns the patch tokens into the slide logit (training details in App.~\ref{app:histo}).
As a baseline without any pretraining, we train a ResNet-18~\cite{he2016deep} from scratch as the patch encoder of the same MIL model, with GroupNorm instead of BatchNorm since a batch holds the patches of a single slide.

\providecommand{\bb}[1]{{\scriptsize\color{gray}#1}}
\begin{table}[!ht]
\centering
\footnotesize
\setlength{\tabcolsep}{3.5pt}
\begin{tabular*}{\linewidth}{@{\extracolsep{\fill}}l ll@{}}
\toprule
Model & PANDA & CAMELYON16 \\
& {\scriptsize\color{gray}bal.\ acc.} & {\scriptsize\color{gray}bal.\ acc.} \\
\midrule
\initrow{3}{From scratch}{}
ResNet-18~\cite{he2016deep} & 35.8 & 54.5 \\
\midrule
\initrow{3}{Domain-specific pretraining}{ABMIL probe}
Phikon-v2 \bb{L}~\cite{filiot2024phikonv2} & 65.3\sd{0.4}$^\dagger$ & 79.8\sd{1.4}$^\dagger$ \\
UNI \bb{L}~\cite{chen2024uni} & 69.6\sd{0.6}$^\dagger$ & 85.0\sd{0.5}$^\dagger$ \\
Gigapath \bb{g}~\cite{xu2024gigapath} & 69.6\sd{0.7}$^\dagger$ & 82.1\sd{0.7}$^\dagger$ \\
RudolfV \bb{L}~\cite{dippel2024rudolfv} & 69.6\sd{0.4}$^\dagger$ & 77.1\sd{1.7}$^\dagger$ \\
Virchow2 \bb{H}~\cite{zimmermann2024virchow2} & 66.4\sd{1.1}$^\dagger$ & \underline{86.5}\sd{0.2}$^\dagger$ \\
H-optimus-0 \bb{g}~\cite{saillard2024hoptimus} & 68.0\sd{0.6}$^\dagger$ & 84.0\sd{0.8}$^\dagger$ \\
Atlas \bb{H}~\cite{alber2025atlas} & \underline{70.5}\sd{0.5}$^\dagger$ & \textbf{86.8}\sd{0.4}$^\dagger$ \\
\midrule
\initrow{3}{Domain-specific pretraining}{LoRA}
H-optimus-0 \bb{g}~\cite{saillard2024hoptimus} & \textbf{74.0} & 86.1 \\
\midrule
\initrow{3}{Natural-image pretraining}{ABMIL probe}
DINOv3 \bb{L}~\cite{simeoni2025dinov3} & 56.8\sd{2.0} & 68.7\sd{2.7} \\
\midrule
\initrow{3}{Natural-image pretraining}{LoRA}
mcDINO \bb{L} (ours) & 66.3\sd{1.7} & 81.5 \\
\bottomrule
\end{tabular*}
\caption{\textbf{Histopathology.} Test balanced accuracy on PANDA (small) and CAMELYON16 (small) under the eva protocol~\cite{kaiko2024eva}. Frozen encoders are scored with eva's ABMIL probe, as the maximum over CLS and CLS+mean read-outs; $\pm$ denotes the standard deviation over five runs or seeds, other entries are single runs.
Our reproduction of frozen H-optimus-0 on the same patches gives 68.6\sd{0.9} on PANDA and 86.3\sd{1.4} on CAMELYON16.
ResNet-18 trains the full schedule (49 and 100 epochs) and is scored at its best validation epoch.
$^\dagger$ As published in~\cite{alber2025atlas}.}
\label{tab:histopathology}
\end{table}

\subsubsection{Results}
Tab.~\ref{tab:histopathology} suggests the following conclusions:
\begin{enumerate}
    \item \textbf{Without pretraining}, slide labels are not enough. ResNet-18 from scratch reaches 35.8 on PANDA, about twice the chance level of six classes, and stays at chance on CAMELYON16 (54.5, test AUC 0.46), where a slide with a micrometastasis contains only a handful of tumour patches.
    \item \textbf{Frozen}, DINOv3 features are clearly worse than pathology features on both tasks: 56.8 \vs 65.3--70.5 on PANDA, and 68.7 \vs 77.1--86.8 on CAMELYON16.
    \item \textbf{LoRA} closes part of the gap. mcDINO gains 9.5 points on PANDA and 12.8 on CAMELYON16 and lands within the range of the frozen pathology encoders on both. 
    \item Adapted with the same LoRA recipe, however, the pathology encoder wins again. H-optimus-0 reaches 74.0 on PANDA, the best result in the table and 7.7 points above mcDINO, and 86.1 on CAMELYON16, 4.6 points above mcDINO.
\end{enumerate}

\paragraph{Take-away.}
Histopathology reverses the picture of the three multichannel fields.
In radiology, microscopy and remote sensing, adapted natural-image features were competitive with or better than domain-specific pretraining; here, pathology pretraining stays ahead after the same adaptation.
This confirms the hypothesis stated at the beginning of this section.
H\&E slides are abundant and homogeneous: one standardized stain, three fixed RGB channels, and pretraining corpora of up to 3.1M slides with $10^4$ to $10^5$ patches each.
Under these conditions, a domain-specific foundation model pays off.
Multichannel scientific imaging meets neither condition, since channel sets change between datasets and pretraining data per channel configuration is scarce.
There, adapting a natural-image model with mid fusion is the better choice.

\subsection{When does domain-specific pretraining pay off?}\label{sec:summary}

\begin{figure}[!ht]
\centering
\includegraphics[width=\linewidth]{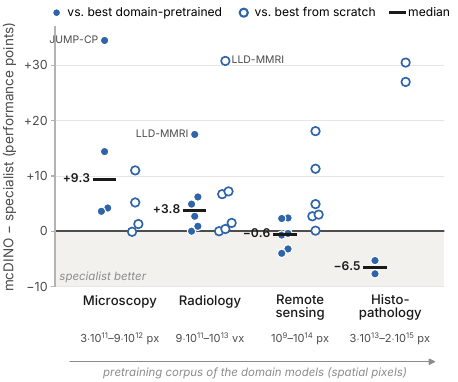}
\caption{\textbf{mcDINO vs.\ domain specialists, per field.}
Each dot is one benchmark: mcDINO's score minus that of the best domain-pretrained model (filled) or the best model trained from scratch (hollow), in performance points.
Bars and numbers: field median of the filled dots.
Below each field: rough pretraining-corpus size of the domain models we compare with, in spatial pixels (channels and timesteps not counted).
Fields are ordered by their largest corpus.}
\label{fig:summary_gap}
\end{figure}

\paragraph{Construction.}
For every benchmark of \cref{sec:exps_radiology,sec:microscopy,sec:exps_satellite,sec:histopathology}, \cref{fig:summary_gap} shows two gaps.
The first is mcDINO minus the best domain-pretrained model, under whichever protocol is best for that model (probe, LoRA or full fine-tuning).
The second is mcDINO minus the best specialized model trained from scratch, \eg nnU-Net and MedNeXt in radiology, ChannelViT, DiChaViT and ChA-MAEViT in microscopy, ResNet-18 and the channel-adaptive ViTs in remote sensing, and ResNet-18 in histopathology.
In remote sensing we use mcDINO with LoRA rank 8, our default.

Corpus sizes are the number of pretraining samples reported for each domain model times a typical sample size, so they are order-of-magnitude estimates.
Microscopy ranges from cell crops (Channel-adaptive DINO, 7.7M images~\cite{delorenci2025scaling}) to full fields of view (MorphEm, 2.8M~\cite{agrawal2026chammi}; OpenPhenom, 2.2M at $2048^2$ pixels~\cite{kraus2024masked}).
Radiology counts voxels: 336k MRI volumes for MARS~\cite{qiu2026large} and 2.1M volumes for nnFoundation~\cite{harsy2026nnfoundation}.
Remote sensing ranges from 127k $96^2$ samples for Galileo~\cite{tseng2025galileo} to 493M $512^2$ RGB images for DINOv3-Sat~\cite{simeoni2025dinov3}.
Histopathology counts 58k to 3.1M slides (\cref{sec:histopathology}) at about $5{\times}10^8$ pixels per slide, the tiles per slide reported for Prov-GigaPath~\cite{xu2024gigapath}.

\paragraph{Observations.}
\begin{enumerate}
    \item Against models trained from scratch, mcDINO is at or above zero on every benchmark except CellPHIE, where it is 0.1 points below ChA-MAEViT.
    \item Against domain-pretrained models, the field medians fall from $+9.3$ (microscopy) and $+3.8$ (radiology) to $-0.6$ (remote sensing) and $-6.5$ (histopathology), in the order of the largest available corpus.
    \item Corpus size alone does not explain this.
    In remote sensing, the five models that beat mcDINO on at least one task (OlmoEarth, TerraMind, Panopticon, CROMA, Prithvi-EO-2.0) are pretrained on $10^{10}$ to $10^{12}$ pixels, no more than the microscopy and radiology corpora.
    What they share with the downstream tasks is the sensor: all of them include Sentinel-2 imagery, or harmonized Landsat/Sentinel-2 imagery for Prithvi-EO-2.0, in their pretraining data.
    DINOv3-Sat, with the largest corpus but RGB input only, is behind mcDINO on all six tasks.
\end{enumerate}

\paragraph{Take-away.}
Domain-specific pretraining pays off where large corpora share the channel set of the downstream task.
Histopathology combines both: corpora of millions of slides and one standardized RGB stain.
Remote sensing meets the second condition in part, through Sentinel-2, and there mcDINO is on par with the best Earth-observation models.
In microscopy and radiology, channel sets change from dataset to dataset, and adapting a natural-image model with mid fusion is the better choice.

\subsection{Channel Alignment and Fusion Depth}
\label{sec:alignment}

In \Cref{sec:where_to_fuse}, MF avoided the failure modes of early and late fusion, in controlled chess experiments and in depth sweeps on JUMP-CP and LLD-MMRI~(Fig.~\ref{fig:where_to_fuse}).
A seminal work in vision-language pretraining~\cite{li2021align} showed that aligning image and text representations before fusing them improves the fused model.
Here, we uncover a related property that emerges when the channels of a scientific image are fed separately through a frozen DINOv3: their representations align most in the middle blocks, near the depth where fusion works best. Where we define the alignment at block $l$, $A(l)$, as the mean linear centered kernel alignment~\cite{kornblith2019similarity} between the patch tokens of all channel pairs.

\begin{figure}[t]
  \centering
  \includegraphics[width=\linewidth]{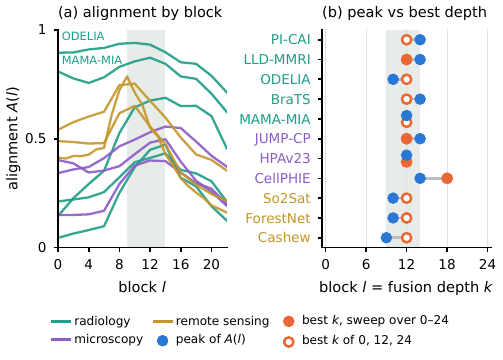}
  \caption{Alignment of frozen DINOv3 ViT-L features.
  (a) $A(l)$ peaks around blocks 9-14 (shaded) for all datasets.
  (b) Block of the alignment peak and best trained fusion depth per dataset.}
  \label{fig:alignment}
\end{figure}

Fig.~\ref{fig:alignment}a shows $A(l)$ on 11 of the 16 multichannel benchmarks (all but CHAMMI, BigEarthNet, EuroSAT, SA Crop Type and autoPET),
and Fig.~\ref{fig:alignment}b compares its peak with the best fusion depth.
The best depth comes from trained models: the early, mid and late fusion arms of the main tables, and finer depth sweeps on four datasets.
We see two things:
(1) $A(l)$ peaks in the middle of the network on every dataset: between blocks 9-14 for ViT-L, and between blocks 4--9 of 12 for ViT-S and ViT-B (Appendix).
(2) Performance trends of trained models agree with the $A(l)$ trends.
MF is the best arm on every benchmark, among the ones we trained
(EF on all fifteen where it applies, LF on six; Tabs.~\ref{tab:rad_cls}, \ref{tab:rad_seg},
\ref{tab:microscopy} and \ref{tab:geobench}). %
Where finer depth sweeps exist, the best depth is close to the alignment peak.
Furthermore, on JUMP-CP and LLD-MMRI, $A(l)$ and trained performance are highly correlated (Spearman 0.95 and 0.83).
Thus, mid-fusion works best near the model depth where channel representations are most aligned, as~\cite{li2021align} would suggest.
This gives a label-free starting point for the fusion depth.

\section{Limitations}
\label{sec:limitations}
mcDINO is most useful where channel configurations change between datasets, which is exactly what limits domain-specific pretraining.
Where large amounts of data with fixed channels exist, as in H\&E histopathology, a domain-specific foundation model remains the better starting point.
As we show on two histopathology benchmarks, PANDA~\cite{bulten2022panda} and CAMELYON16~\cite{bejnordi2017camelyon16} (Sec.~\ref{sec:histopathology}), mcDINO approaches frozen pathology encoders with a linear probe despite no pathology-specific pretraining, but falls clearly behind once these encoders are adapted with the same LoRA recipe.
Furthermore, we study a single backbone family, DINOv3, and our fusion layer assumes a fixed set of channels per dataset.
Using other RGB foundation models as backbones, as well as fusion operators that handle a varying number of channels, is an interesting avenue for future work.

\section{Conclusion}
\label{sec:conclude}
We revisited the need for domain-specific pretraining in scientific imaging. Across radiology, microscopy and remote sensing, we found that a single vision transformer pretrained on natural images can rival or surpass specialized models on a wide range of classification and segmentation tasks. Key to this transfer is how imaging channels are combined. Our proposed mid-fusion architecture, mcDINO, consistently improves upon early fusion, with increasingly large gains as the number of channels grows.

The advantages of domain-specific pretraining are less uniform than its widespread adoption might suggest. They are most pronounced in H\&E histopathology, where large pretraining corpora share a standardized imaging protocol, and on selected remote-sensing tasks where pretraining and downstream sensors coincide.

Our findings suggest that adapting existing general-purpose foundation models should be a first consideration before undertaking costly domain-specific pretraining, particularly in scientific imaging fields with scarce data access and heterogeneous channel configurations.

{
    \small
    \bibliographystyle{ieeenat_fullname}
    \bibliography{main}
}

\twocolumn[\centering\Large\textbf{\thetitle}\\\vspace{0.5em}Appendix\\\vspace{1.0em}]
\appendix

We provide the following details in the appendix.
\cref{app:impl} describes the training settings, task heads and compute cost, and \cref{app:datasets} the datasets and splits.
\cref{app:fields} provides, for each field, the protocol, the baselines and how the input is handled.
\cref{app:fusion_analysis} extends the fusion analysis of \cref{sec:where_to_fuse,sec:alignment}:
we describe in detail how the chess dataset is built, provide ablations of fusion depth and fusion operation,
and the channel alignment for every dataset and backbone size.

\section{Implementation}\label{app:impl}            %
\subsection{Implementation details}\label{app:details}
Tab.~\ref{tab:impl_details} lists the training settings of mcDINO per dataset. The model, heads and optimizer shared across all datasets are described below.

\paragraph{Model.}
mcDINO adapts DINOv3 ViT-L/16~\cite{simeoni2025dinov3} with LoRA~\cite{hu2022lora} of rank 8 ($\alpha{=}16$) on the query, key, value and MLP projections of every transformer block.
The channels are fused after block $k{=}12$ of 24 ($k{=}6$ of 12 for ViT-S/16). The fusion layer is initialized as the mean over the channels.

\paragraph{Classification head.}
The encoder returns one class token per image, which is then processed by a linear prediction head.
For 3D volumes, the class tokens of all slices are first combined via gated attention pooling~\cite{ilse2018attention} (hidden width 128), followed by the same linear layer.

\paragraph{Segmentation head.}
We use a U-Net-style decoder~\cite{ronneberger2015u} with five resolution levels to progressively upscale from the ViT patch grid ($1/16$ of the input resolution) to full resolution.
The tokens of the last block are projected to 256 channels and upsampled by a factor of two per level with transposed convolutions. Every level ends in a residual block of two $3{\times}3{\times}3$ convolutions with group normalization~\cite{wu2018group} and SiLU~\cite{elfwing2018sigmoid}.
The decoder receives two kinds of skip connections.
First, since $16{\times}16$ patches are too coarse for fine boundaries, a residual CNN on the input image provides a feature map at every level (32, 32, 64, 128 and 192 channels, with 2, 4, 4, 2 and 1 residual blocks).
Second, the tokens of ViT blocks 6, 12 and 18 are upsampled with transposed convolutions and enter at $1/2$, $1/4$ and $1/8$ resolution (64, 128 and 256 channels).
Block 6 lies before the fusion and has one token per channel. These are concatenated and reduced by a $1{\times}1{\times}1$ convolution.
All convolutions are 3D, so the slices of a volume are decoded jointly.
The loss is the sum of cross-entropy and soft Dice~\cite{milletari2016v}, as in nnU-Net~\cite{isensee2021nnu}, applied to the output and, with weights halving per level, to the coarser decoder stages (deep supervision~\cite{lee2015deeply}).

\paragraph{Optimization.}
We train the LoRA weights with Muon~\cite{jordan2024muon} and all other trained parameters with AdamW~\cite{loshchilov2019decoupled}, at the same learning rate.
The learning rate warms up linearly over 200 steps (500 in radiology) and then follows a cosine decay~\cite{loshchilov2017sgdr} to 1\,\% of its peak. Gradients are clipped to norm 1.
We track and evaluate an exponential moving average (EMA) of the weights.
Outside radiology, the epoch with the best validation score is selected, and the test split is evaluated once; radiology uses cross-validation (\cref{app:rad}).
Inputs are normalized as listed in Tab.~\ref{tab:impl_details}. In remote sensing, each band is standardized with the band statistics of GEO-Bench~\cite{lacoste2023geo}.
Runs use one NVIDIA RTX PRO 6000 GPU (96\,GB).

\providecolor{histcol}{HTML}{C2185B}
\providecommand{\mctodo}[1]{\textcolor{red}{[TODO: #1]}}
\providecommand{\fieldrow}[3]{\multicolumn{9}{@{}l}{\textcolor{#1}{\textbf{#2}}\ \ {\scriptsize\color{gray}#3}}\\[1pt]}
\begin{table*}[ht]
\centering
\footnotesize
\setlength{\tabcolsep}{4pt}
\begin{tabular*}{\textwidth}{@{\extracolsep{\fill}}l l r r l l l l l@{}}
\toprule
Dataset & Input & Epochs & Batch & Optimizer, lr & Weight decay & EMA & Augmentation & Normalization \\
\midrule
\fieldrow{radcol}{Radiology}{}
PI-CAI & $24{\times}256^2$ & 417 & 8 & Muon + AdamW, $5{\times}10^{-4}$ & 0.005 & 0.999 & nnU-Net default & per img \& channel \\
ODELIA & ${\le}96{\times}224{\times}192$ & 178 & 8 & Muon + AdamW, $5{\times}10^{-4}$ & 0.005 & 0.999 & affine, intensity & per img \& channel \\
LLD-MMRI & $32{\times}224^2$ & 1,256 & 8 & Muon + AdamW, $5{\times}10^{-4}$ & 0.005 & 0.999 & nnU-Net default & per img \& channel \\
BraTS 2023 & $128^3$ & 500 & 8 & Muon + AdamW, $5{\times}10^{-4}$ & 0.005 & 0.999 & nnU-Net default & in brain mask \\
MAMA-MIA & ${\le}80{\times}256^2$ & 417 & 8 & Muon + AdamW, $5{\times}10^{-4}$ & 0.005 & 0.999 & flips, affine, intensity & per img \& channel \\
autoPET & $128^3$ & 602 & 8 & Muon + AdamW, $5{\times}10^{-4}$ & 0.005 & 0.999 & nnU-Net default & global, per channel \\
\midrule
\fieldrow{miccol}{Microscopy}{}
HPAv23 & $256\to224$ & 1 & 32 & Muon + AdamW, $5{\times}10^{-4}$ & 0.005 & 0.999 & flips, rot.\ 90° & per img \& channel \\
CellPHIE & $64\to224$ & 15 & 32 & Muon + AdamW, $5{\times}10^{-4}$ & 0.005 & 0.999 & flips, rot.\ 90° & per img \& channel \\
JUMP-CP & $224$ & 10 & 32 & Muon + AdamW, $5{\times}10^{-4}$ & 0.005 & 0.999 & flips, rot.\ 90° & per img \& channel \\
CHAMMI & $160$--$512\to224$ & 10 & 32 & Muon + AdamW, $5{\times}10^{-4}$ & 0.005 & 0.999 & flips, rot.\ 90° & per img \& channel \\
\midrule
\fieldrow{rscol}{Remote sensing}{}
So2Sat & $32\to224$ & 10 & 8 & Muon + AdamW, $5{\times}10^{-4}$ & 0.005 & 0.999 & flips, rot.\ 90° & per band \\
BigEarthNet & $120\to224$ & 10 & 8 & Muon + AdamW, $5{\times}10^{-4}$ & 0.005 & 0.999 & flips, rot.\ 90° & per band \\
EuroSAT & $64\to224$ & 40 & 8 & Muon + AdamW, $5{\times}10^{-4}$ & 0.005 & 0.999 & flips, rot.\ 90° & per band \\
ForestNet & $332\to224$ & 40 & 8 & Muon + AdamW, $5{\times}10^{-4}$ & 0.005 & 0.999 & flips, rot.\ 90° & per band \\
Cashew Plantation & $256$ & 375 & 8 & Muon + AdamW, $5{\times}10^{-4}$ & 0.005 & 0.999 & flips, rot.\ 90° & per band, clipped \\
SA Crop Type & $256$ & 40 & 8 & Muon + AdamW, $5{\times}10^{-4}$ & 0.005 & 0.999 & flips, rot.\ 90° & per band, clipped \\
\midrule
\fieldrow{histcol}{Histopathology}{}
PANDA & $\le$200$\times$224 & 50 & 8 & Muon + AdamW, $5{\times}10^{-4}$ & 0.005 & 0.999 & flips, rot.\ 90°, HED & ImageNet \\
CAMELYON16 & $\le$1000$\times$224 & 100 & 8 & Muon + AdamW, $5{\times}10^{-4}$ & 0.005 & 0.9956 & flips, rot.\ 90°, HED & ImageNet \\
\bottomrule
\end{tabular*}
\caption{\textbf{Training settings of mcDINO.}
Batch: effective batch size.
EMA: decay of the weight average.
Shared settings are given in the text.
Radiology datasets use the equivalent of 1{,}000 nnU-Net~\cite{isensee2021nnu} epochs, matched for every radiology baseline.
}
\label{tab:impl_details}
\end{table*}   %
\subsection{Compute cost}\label{app:cost}

Tab.~\ref{tab:app_cost} compares the cost of mcDINO with the baselines we trained ourselves, at the input shapes of one remote-sensing and one microscopy dataset.
Per epoch, mcDINO-L costs less than late and continuous fusion (48 \vs 69 and 153\,s on ForestNet), and it reaches its best validation score early.
On ForestNet it gets there in 6.7 minutes, against 69 for DINOv3-CF and 74 for ChannelViT-L, which also score lower on the test split (58.9 and 40.8 accuracy, single runs, \vs 61.6).
On CellPHIE, it needs 71 minutes, a tenth of the time of ChA-MAEViT, the best model trained from scratch. 
On BraTS, an mcDINO epoch takes 280\,s, much less than DINOv3-CF (790\,s) but more than the 3D CNN MedNeXt-L (93\,s; Tab.~\ref{tab:app_cost_brats}).
However, mcDINO is more sample efficient: it reaches its best checkpoint after 550 nnU-Net-epochs, against 1{,}000 for MedNeXt-L, which narrows the gap in \emph{time to best} (43 \vs 26\,h; 143\,h for DINOv3-CF). Compressing the $z$ dimension, \eg by convolving over the $z$ axis, could reduce this cost further.

\begin{table}[!ht]
\footnotesize
\setlength{\tabcolsep}{3pt}
\begin{tabular*}{\linewidth}{@{\extracolsep{\fill}}l r rr rr@{}}
\toprule
Model & Trained & \multicolumn{2}{c}{ForestNet {\scriptsize\color{gray}6 ch.}} & \multicolumn{2}{c}{CellPHIE {\scriptsize\color{gray}14 ch.}} \\
& {\scriptsize\color{gray}params, M} & {\scriptsize\color{gray}s / epoch} & {\scriptsize\color{gray}to best, min} & {\scriptsize\color{gray}s / epoch} & {\scriptsize\color{gray}to best, min} \\
\midrule
ResNet-18 & 11.2 & 2.5 & 1.5 & 8.2 & n/a \\
ChannelViT-S$^a$ & 21.5 & 7.5 & 6.1 & 110$^c$ & 185 \\
DiChaViT-S & 21.5 & 6.6 & 4.4 & 118 & 163 \\
ChA-MAEViT-S$^b$ & 22.9 & 28 & 24 & 672 & 694 \\
ChannelViT-L$^a$ & 302.8 & 52$^c$ & 74 & 730$^c$ & n/a \\
\midrule
DINOv3-EF L & 4.7 & 27 & 10 & 82 & 13 \\
DINOv3-LF L & 9.5 & 69 & 31 & 1070 & 71 \\
DINOv3-CF L & 3.2 & 153 & 69 & 1906$^c$ & 216 \\
mcDINO S & 1.5 & 8.5 & 2.0 & 97 & 13 \\
\textbf{mcDINO L} & 9.5 & 48 & 6.7 & 586 & 71 \\
\bottomrule
\end{tabular*}
\caption{\textbf{Compute cost}: seconds for one training epoch on one NVIDIA RTX PRO 6000 Blackwell (96\,GB), at $224{\times}224$ pixels, with bf16, in the fastest of eager execution and \texttt{torch.compile} in its default and reduce-overhead modes.
The time counts a full training step (forward, backward and optimiser update) of the model only, without data loading.
Every model runs at the batch size of its recipe: 8 (ForestNet) and 32 (CellPHIE) for mcDINO, the DINOv3 variants and ResNet-18, 256 for ChannelViT, 128 and 64 for DiChaViT, 128 and 80 for ChA-MAEViT.
Trained: trained parameters at 6 channels.
To best: time until the epoch with the best validation score (mean epoch over seeds where there are several).
The recipes train for 40 (ForestNet) and 15 (CellPHIE) epochs for mcDINO and the DINOv3 variants, 60 for ResNet-18 and 100 for the models from scratch.
n/a: not trained on this dataset.
$^a$Trains on a random subset of the channels in every step.
$^b$Runs in 32-bit precision, as in the authors' recipe.
$^c$The recipe batch does not fit into memory: the same epoch in batches of 128 (ChannelViT-S), 64 and 32 (ChannelViT-L) and 16 (DINOv3-CF), \ie the compute of gradient accumulation.}
\label{tab:app_cost}
\end{table}

\begin{table}[!ht]
\footnotesize
\setlength{\tabcolsep}{3pt}
\begin{tabular*}{\linewidth}{@{\extracolsep{\fill}}l r l r r@{}}
\toprule
Model & Trained & Input & BraTS 2023 & {\scriptsize\color{gray}} \\
& {\scriptsize\color{gray}params, M} & {\scriptsize\color{gray}patch $\times$ batch} & {\scriptsize\color{gray}s / epoch} & {\scriptsize\color{gray} to best, h} \\
\midrule
nnU-Net (ResEnc-L) & 102.4 &  $160^2{\times}192 \times 3$ & 46 & 19.1 \\
MedNeXt-L & 61.8 & $128^3 \times 2$ & 93 & 25.8 \\
UNETR++ & 42.6 & $128^3 \times 2$ & 10 & 2.8 \\
\midrule
MARS$^a$ & 72.8 & $128^3 \times 2$ & 92 & 25.6 \\
nnF CNN & 102.4 & $128^3 \times 2$ & 21 & 5.8 \\
nnF ViT & 544.4 & $128^3 \times 2$ & 68 & 18.9 \\
\midrule
DinoUNet$^b$ & 20.0 & $512^2 \times 12$ (2D) & 11.5 & 19.2 \\
\midrule
DINOv3-EF & 58.4 & $128^3 \times 8^c$ & 242 & 30.2 \\
DINOv3-CF & 76.4 & $128^3 \times 8^c$ & 790 & 143 \\
mcDINO S & 43.0 & $128^3 \times 8$ & 117 & 16.2 \\
\textbf{mcDINO} & 66.8 & $128^3 \times 8^c$ & 280 & 42.8 \\
\bottomrule
\end{tabular*}
\caption{\textbf{Compute cost on BraTS 2023}: seconds for one training epoch and time to best checkpoint, same protocol as Tab.~\ref{tab:app_cost} (one NVIDIA RTX PRO 6000 Blackwell, full training step of the model only, without data loading, fastest of eager execution and \texttt{torch.compile} default and reduce-overhead), in each model's mixed precision (fp16 for the nnU-Net-based trainers, bf16 for the DINOv3 models).
Each model at the patch, batch and optimiser of its recipe (\cref{app:rad}).
One epoch here is defined as in nnU-Net: 250 iterations at batch 2, \ie 500 training samples. 
To best: time until the epoch with the best validation score.
mcDINO with fusion after block 12 (L) or 6 (S). DINOv3-CF processes all four streams apart through all 24 blocks, with cross-channel attention in every block.
$^a$Eager only: \texttt{torch.compile} fails on SwinUNETR.
$^b$ViT-L backbone (frozen) with the authors' adapter; the ViT-S variant takes 5.0\,s per epoch (8.3\,h).
$^c$Effective batch size 8, obtained by gradient accumulation over physical batches of 4 (DINOv3-EF and mcDINO-S) or 2 (DINOv3-CF and mcDINO-L), in order to fit into memory.}
\label{tab:app_cost_brats}
\end{table}

\providecommand{\mctodo}[1]{\textcolor{red}{[TODO: #1]}}
\section{Datasets}\label{app:datasets}

\begin{figure*}[!ht]
\centering
\includegraphics[width=\linewidth]{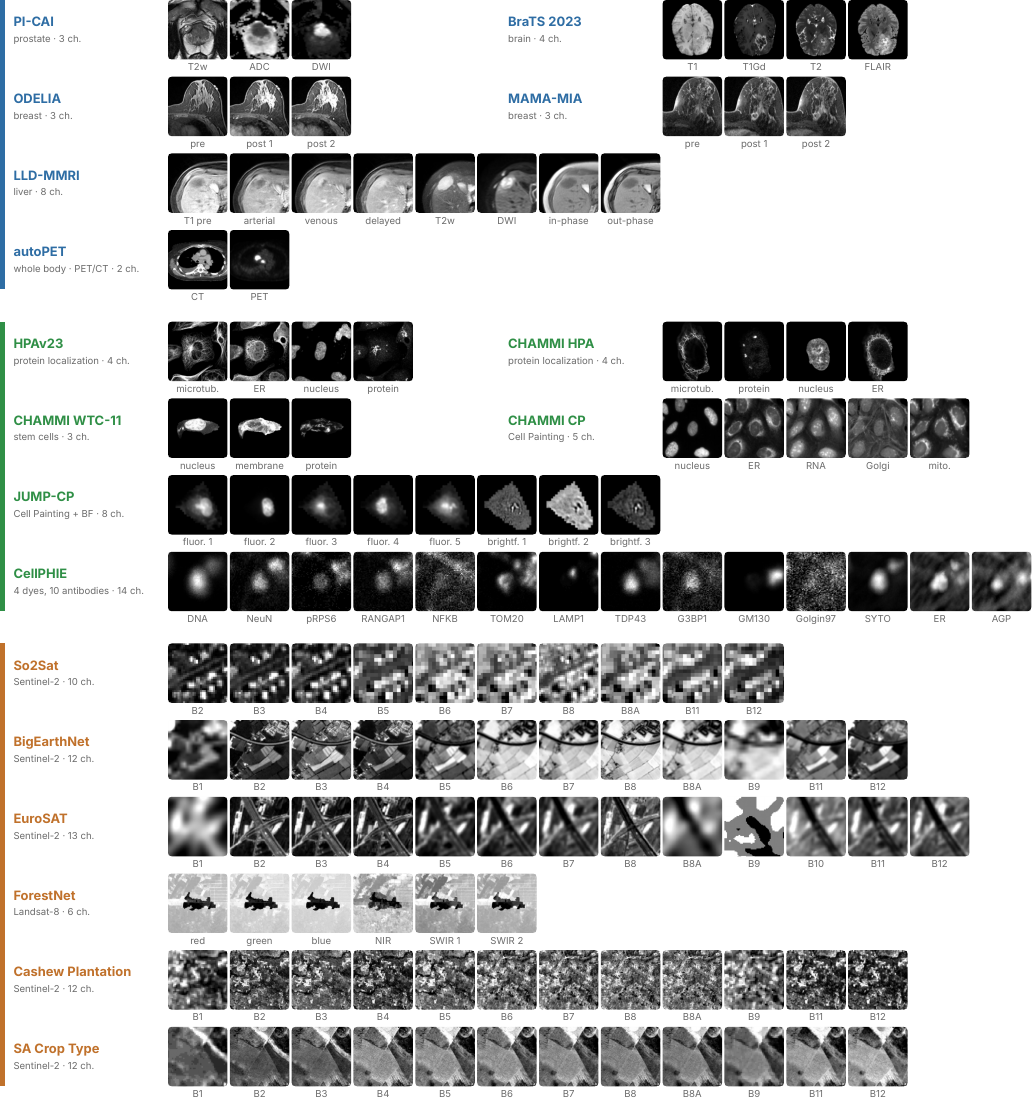}
\caption{\textbf{One sample per dataset, every channel shown as its own image.}
The datasets have 2 to 14 channels: MRI sequences, contrast phases, CT and PET in radiology (one slice of the 3D volume), stains in microscopy, and spectral bands in remote sensing.}
\label{fig:datasets}
\end{figure*}

\begin{table}[!ht]
\centering
\footnotesize
\setlength{\tabcolsep}{3pt}
\begin{tabular*}{\linewidth}{@{\extracolsep{\fill}}l l r r r@{}}
\toprule
Dataset & Image & Train & Val. & Test \\
\midrule
\multicolumn{5}{@{}l}{\textcolor{radcol}{\textbf{Radiology}}\ \ {\scriptsize\color{gray}patients, five folds}}\\[1pt]
PI-CAI & $23{\times}384^2$ & 1{,}200 & 300 & 100$^h$ \\
ODELIA & $90{\times}384{\times}224$ & 409 & 102 & -- \\
LLD-MMRI & $32{\times}224^2$ & 398 & 100 & -- \\
BraTS 2023 & $140{\times}171{\times}137$ & 1{,}001 & 250 & -- \\
MAMA-MIA & $80{\times}256^2$ & 1{,}206 & 300 & 516$^h$ \\
autoPET & $143{\times}149^2$ & 830 & 208 & -- \\
\midrule
\multicolumn{5}{@{}l}{\textcolor{miccol}{\textbf{Microscopy}}\ \ {\scriptsize\color{gray}cells}}\\[1pt]
HPAv23$^a$ & $256^2$ & 799{,}388 & 101{,}749 & 217{,}579 \\
CellPHIE$^b$ & $64^2$ & 41{,}203 & 4{,}579 & 11{,}239 \\
JUMP-CP & $224^2$ & 137{,}536 & 45{,}845 & 45{,}847 \\
CHAMMI WTC-11$^c$ & $238{\times}374$ & 27{,}955 & 3{,}105 & 34{,}043 \\
CHAMMI HPA$^c$ & $512^2$ & 29{,}452 & 3{,}273 & 34{,}211 \\
CHAMMI CP$^c$ & $160^2$ & 32{,}725 & 3{,}635 & 51{,}885 \\
\midrule
\multicolumn{5}{@{}l}{\textcolor{rscol}{\textbf{Remote sensing}}\ \ {\scriptsize\color{gray}images}}\\[1pt]
So2Sat & $32^2$ & 19{,}992 & 986 & 986 \\
BigEarthNet & $120^2$ & 20{,}000 & 1{,}000 & 1{,}000 \\
EuroSAT & $64^2$ & 2{,}000 & 1{,}000 & 1{,}000 \\
ForestNet & $332^2$ & 6{,}464 & 989 & 993 \\
Cashew Plantation & $256^2$ & 1{,}350 & 400 & 50 \\
SA Crop Type & $256^2$ & 3{,}000 & 1{,}000 & 1{,}000 \\
\midrule
\multicolumn{5}{@{}l}{\textcolor{histcol}{\textbf{Histopathology}}\ \ {\scriptsize\color{gray}slides, eva splits}}\\[1pt]
PANDA & ${\le}200{\times}224^2$ & 952 & 475 & 475 \\
CAMELYON16 & ${\le}1{,}000{\times}224^2$ & 216 & 54 & 129 \\
\bottomrule
\end{tabular*}
\caption{\textbf{Splits.} Image: size in pixels as stored.
Radiology: mean size of one cross-validation fold.
Remote sensing: GEO-Bench's default partition, unchanged. Histopathology: patches per slide $\times$ patch size.
$^a$Split by antibody (10{,}358 / 1{,}470 / 3{,}420), so all cells of an antibody are in the same split; checkpoints are selected on a fixed random subset of 20{,}000 validation cells.
$^b$Validation: a 10\,\% hold-out of the 45{,}782 cells of the released training split.
$^c$Validation: a 10\,\% per-class hold-out of the released training split; Test: the images of all benchmark tasks. WTC-11 images are centre-cropped to $238^2$.
$^h$Hidden set, scored by the challenge organizers.}
\label{tab:app_datasets}
\end{table}
We evaluate on sixteen multichannel benchmarks from three fields, with 2 to 14 channels, and on two histopathology benchmarks (PANDA, CAMELYON16).
What a channel is differs by field: an MRI sequence or contrast phase in radiology, a stain in cell microscopy, a spectral band in remote sensing.
Histopathology slides are standard RGB images, so they have no channel-fusion problem.
Fig.~\ref{fig:datasets} shows one sample of each multichannel dataset with all of its channels, and Tab.~\ref{tab:app_datasets} lists the splits of all datasets.
The histopathology setups are described in \cref{sec:histopathology} and \cref{app:histo}.

\paragraph{Radiology.}
We split each dataset into three 80-20 folds by patient and report the mean over the non-overlapping validation sets.
ODELIA uses the pre-contrast and the first two post-contrast phases.
autoPET uses autoPET-III-Lite, a public release of the lesion-positive FDG and PSMA PET/CT studies of the autoPET III challenge (1{,}038 cases), with CT and PET (SUV) as channels. All autoPET models train at half the median resolution ($6.0\times5.5\times5.5$\,mm instead of $3.0\times2.7\times2.7$\,mm) for computational efficiency.
The eight LLD-MMRI sequences are not registered to each other and differ in resolution.
We therefore crop each sequence to a box of $128{\times}128{\times}96$\,mm around the lesion annotation and resample it to $224{\times}224{\times}32$ voxels.

\paragraph{Microscopy.}
HPAv23 and CellPHIE are used as released by CHAMMI-75~\cite{agrawal2026chammi}, with its splits.
CellPHIE stains each neuron with four dyes (DNA, SYTO, ER, AGP) and ten antibodies.
JUMP-CP uses plate BR00116991 with the split of ChannelViT~\cite{bao2024channelvit}.
Cells in CellPHIE and JUMP-CP are masked, so that a crop shows one cell.

\paragraph{Remote sensing.}
All six tasks use the GEO-Bench splits~\cite{lacoste2023geo}.
For So2Sat we follow OlmoEarth~\cite{herzog2026olmoearth} and use only the ten Sentinel-2 bands, not the eight Sentinel-1 channels.

\section{Results per field}\label{app:fields}         %
\subsection{Radiology details}\label{app:rad}
\paragraph{Protocol.}
Within each benchmark, models are trained on the same preprocessed volumes and folds, with matched augmentation and training budgets (\#samples seen).
We select the epoch that maximizes the validation score averaged over the three folds, choosing between the main and EMA weights.
We report the corresponding cross-validation performance. For classification, $\pm$ is the s.d.\ of 2{,}000 case-level bootstrap resamples, stratified by fold; for segmentation, it is the s.d.\ over the three folds. Independent hidden-set evaluations are additionally provided for PI-CAI and MAMA-MIA.
Metrics: PI-CAI~\cite{saha2024artificial}, patient AUROC; ODELIA~\cite{muller2025european}, the challenge score (mean of AUROC, sensitivity at 90\,\% specificity and specificity at 90\,\% sensitivity); LLD-MMRI~\cite{lou2025sdr}, macro-F1; BraTS~\cite{baid2021brats}, the official lesion-wise Dice, averaged over WT, TC and ET; MAMA-MIA~\cite{garrucho2026mama} and autoPET~\cite{gatidis2022whole,jeblick2026whole}, Dice.

\paragraph{Baselines.}
\emph{Classification.} All models train in our code with the recipe of mcDINO; the networks and weights are the authors'.
CNNs (ResNet-18~\cite{he2016deep,chen2019med3d}, ConvNeXt-L~\cite{liu2022convnet}, nnF CNN~\cite{harsy2026nnfoundation}) use learning rate $3{\times}10^{-4}$, transformers (nnF ViT~\cite{harsy2026nnfoundation}, MARS~\cite{qiu2026large}) $10^{-4}$, and the DINOv3~\cite{simeoni2025dinov3} models $5{\times}10^{-4}$, as mcDINO.
ResNet-18 and ConvNeXt-L (MedNeXt-L~\cite{roy2023mednext}, a 3D ConvNeXt) train from scratch; nnF and MARS start from their released checkpoints.
DINOv3-EF keeps the pretrained patch embedding for $C{=}3$ and replaces it with a randomly initialized $C$-channel one otherwise (LLD-MMRI).
AnyMC3D~\cite{liu2026revisiting}, whose code is not released, is our reimplementation: the backbone with LoRA~\cite{hu2022lora} runs once per channel and the channels are fused after the last block; DINOv3, frozen, does the same with a frozen backbone and trains only the head.
\emph{Segmentation.} mcDINO and the baselines run in nnU-Net v2~\cite{isensee2021nnu}, each with the authors' network and recipe; they share with mcDINO the preprocessed volumes, folds and evaluation: our lesion-wise evaluator with 8$\times$ mirror test-time augmentation on BraTS, and Dice without test-time augmentation on MAMA-MIA and autoPET:
nnU-Net with the residual encoder preset ResEnc-L~\cite{isensee2024nnu}, 3d\_fullres, 1{,}000 epochs;
MedNeXt-L (kernel 3), AdamW~\cite{loshchilov2019decoupled} $10^{-3}$, polynomial decay over 1{,}000 epochs;
UNETR++~\cite{shaker2024unetr}, SGD $10^{-2}$ over 1{,}000 epochs at its fixed $128^3$ patch;
nnF CNN and ViT, the nnFoundation fine-tuning trainers;
MARS (SwinUNETR-B~\cite{hatamizadeh2021swin}), our fine-tuning recipe, since the authors' nnU-Net variant is not released;
DinoUNet~\cite{li2026dino}, the authors' network and recipe.
On autoPET, MedNeXt-L and UNETR++ diverged in fp16 mixed precision (NaN losses), so they train in bf16; UNETR++ diverged in bf16 too and also clips gradients to norm 1.

\paragraph{Challenge submissions.} The organizers ran our Docker container on their hidden sets; we never see the test images or labels.

\textit{PI-CAI}: mcDINO models were trained with two task heads: a patient-level csPCa classification head and a lesion segmentation head classifying each voxel as either background, benign tissue or malignant tissue. Inputs were T2, high b-value DWI and ADC maps. We submitted an ensemble of 3 models, each trained on 80\% of the public PI-CAI training data (1500 cases) with a different held-out split. 
As standard in this challenge, lesion detection maps are created by extracting lesion candidates with dynamic thresholding~\cite{bosma2023reportguided} which are assigned their peak probability as a confidence. We shared our model in a Docker container with the challenge organizers, who evaluated performance independently on their hidden tuning dataset (100 cases from 3 centers).

\textit{MAMA-MIA:} mcDINO models were trained with a segmentation head classifying each voxel as background, breast tissue or tumor. Patch-level tumor-presence was used as auxiliary supervision signal. Inputs were the pre-contrast and first two post-contrast phases. We submitted an ensemble of 5 models trained on a 5 fold split of the 1,506 public training cases. At test time, each case is bias-corrected, resampled to $0.75\times0.75\times2.0$\,mm, cropped around the breast bounding box provided by the organizers, and z-scored. The tumor probabilities of the 5 models are averaged and resampled to the native image grid. The mask is obtained by thresholding at 0.5, lowered in steps of 0.05 down to 0.1 if no voxel passes. We keep the largest connected component and any component within 30\,mm of it, or all components if the largest is diffuse (bounding-box fill $<0.2$) and a distant component of at least 750\,mm$^3$ would otherwise be removed. Our model was shipped in a Docker container and the organizers evaluated it independently on the hidden test set (516 cases). The final score is the mean of performance (Dice and 95th-percentile Hausdorff distance normalized by 150\,mm) and fairness across age, menopausal status and breast density subgroups~\cite{garrucho2026mama}.

\paragraph{Take-away.}
In radiology, mcDINO is the only model that is first or tied for first on all six benchmarks. In classification, it leads the next-best model by 2.0 to 7.5 points, and the best radiology foundation model by 4.9 to 17.5 points.
In segmentation, well-tuned models trained from scratch remain hard to beat; mcDINO ties the best model on BraTS (MedNeXt-L) and MAMA-MIA (MARS) and leads on autoPET, by 0.9 points over nnF CNN.
No domain-specific model is consistently best.
nnF ViT leads them in classification, while in segmentation nnF CNN beats nnF ViT on BraTS, MARS leads on MAMA-MIA and nnF CNN on autoPET.
Mid fusion improves over early fusion by 2.0 to 19.4 points in classification and by 0.3 to 1.6 points in segmentation.
On the hidden sets, scored by the organizers, mcDINO is ahead of the best published entry by 3.1 points on PI-CAI and 0.3 points on MAMA-MIA.
Pretraining on 2.1M or 336k MRI volumes thus does not give a better starting point than natural-image DINOv3 adapted with mid fusion.
One backbone and one recipe serve classification and segmentation across four organs and whole-body PET/CT.

\subsection{Microscopy details}\label{app:mic}

\paragraph{Protocol.}
HPAv23 and CellPHIE use the splits of CHAMMI-75~\cite{agrawal2026chammi}, JUMP-CP the split of ChannelViT~\cite{bao2024channelvit} (Tab.~\ref{tab:app_datasets}).
Metrics: macro average precision over the 19 localization classes (HPAv23), the benchmark's AUC (CellPHIE) and top-1 accuracy over the 161 compounds (JUMP-CP).
Trained models, i.e.\ mcDINO, the DINOv3 fusion variants, the LoRA baselines and the models trained from scratch, are scored with their own classification head on the test split, at the checkpoint with the best validation score.
Only the frozen encoders are scored with a probe: the benchmark's MLP probe for HPAv23 (mean of its two seeds), the benchmark's logistic regression on per-channel PCA features at the native $64{\times}64$ pixels for CellPHIE, and our own linear probe for JUMP-CP, with its hyperparameters selected on validation.
On HPAv23, the benchmark's MLP probe on mcDINO features scores 1.7 points below mcDINO's own head (one seed), so the probe would understate the trained models.
On CHAMMI (Tab.~\ref{tab:chammi} in Sec.~\ref{sec:microscopy}), mcDINO is one model trained on the training split of all three sub-datasets (10 epochs, effective batch 32,
Muon + AdamW, EMA 0.999, checkpoint selected on a 10\% hold-out of the training classes), fusion after block 12 (L) or 6 (S).
A semantic channel embedding (8 stains) is shared across sub-datasets. The fusion projection and the classifier are per sub-dataset.

\paragraph{Baselines.}
\emph{From scratch.}
ChannelViT and DiChaViT are trained with the DiChaViT code~\cite{pham2024dichavit}, ChA-MAEViT with its authors' code~\cite{pham2025chamaevit}, all as ViT-S/16 with the authors' recipe.
Training runs for 15 epochs on HPAv23 (224 pixels, two warm-up epochs) and 100 epochs on CellPHIE.
On CellPHIE, ChannelViT and DiChaViT see $112{\times}112$ inputs.
ChA-MAEViT is reported at 224 pixels; at 112 pixels it reaches 89.9\sd{0.3} (S) and 89.7 (B).
On HPAv23, ChA-MAEViT peaks at epoch 4 and overfits afterwards.
JUMP-CP numbers of these models are as published~\cite{pham2024dichavit,pham2025chamaevit}.
\emph{Frozen.}
Cell-DINO~\cite{moutakanni2025celldino} is early fusion with a fixed four-channel patch embedding, so it only applies to HPAv23.
There we feed it $384{\times}384$ inputs and use the class tokens of its last four blocks, both chosen on validation; at 256 pixels with the last class token it reaches 65.3.
OpenPhenom~\cite{kraus2024masked} runs through the benchmark's wrapper.
\emph{LoRA.}
MorphEm~\cite{agrawal2026chammi} and Channel-adaptive DINO~\cite{delorenci2025scaling} keep their own fusion, a bag of channels whose per-channel class tokens are concatenated after the last block.
They receive our LoRA and training loop but no mid fusion with batch size 128.
\emph{Fusion variants.}
DINOv3-EF, -LF and -CF share backbone and adaptation recipe with mcDINO.
They fuse the channels at the input (EF), after the last block (LF), or after the last block \textit{with} cross-channel attention in every previous block (CF).

\paragraph{ViT-S.}
mcDINO-S fuses after block 6 of 12 and otherwise follows the recipe of mcDINO-L; on JUMP-CP it trains for 40 epochs.

\paragraph{Cost of continuous fusion.}
With one RTX PRO 6000, ViT-L, bf16, \texttt{torch.compile} and batch 16, at HPAv23 input shapes, mcDINO processes 197 cells/s and needs 0.54\,GiB per cell.
DINOv3-CF processes 51 cells/s and needs 1.07\,GiB per cell, \ie it is $3.9{\times}$ slower and needs twice the memory.
Late fusion reaches 131 cells/s and early fusion 407 cells/s.
At CellPHIE input shapes ($224{\times}224$ pixels, batch 32), one epoch takes 9.8 minutes for mcDINO and 31.8 for DINOv3-CF (Tab.~\ref{tab:app_cost}).

\paragraph{Take-away.}
In microscopy, domain-specific pretraining does not pay off once models are adapted.
With the same LoRA and training loop, the microscopy encoders MorphEm and Channel-adaptive DINO at best match DINOv3 with plain late fusion.
mcDINO, starting from the same natural-image weights, leads all baselines on HPAv23 and JUMP-CP.
On CellPHIE it is on par with ChA-MAEViT, the best model trained from scratch.
On CHAMMI, one mcDINO model serves three channel configurations and matches the best published score without any of its microscopy-specific training tricks.
Transfer to unseen Cell Painting plates remains hard for fine-tuned model, especially of ViT-L size, presumably because they are more likely to learn the well shortcut.

\subsection{Remote sensing details}\label{app:remote}

\paragraph{Protocol.}
All six tasks of Tab.~\ref{tab:geobench} use GEO-Bench's default partition~\cite{lacoste2023geo} without changes (Tab.~\ref{tab:app_datasets}).
Each model is trained on the training split, the checkpoint with the best validation score (EMA weights) is kept, and the test split is evaluated once.
Metrics: top-1 accuracy on So2Sat, ForestNet and EuroSAT; micro-F1 at a threshold of 0.5 over the 43 labels of BigEarthNet; mIoU on Cashew Plantation and SA Crop Type, computed from one confusion matrix over the whole test split.
$\pm$ is the standard deviation over three seeds.

\paragraph{Input handling.}
For So2Sat we use the ten Sentinel-2 bands and drop the eight Sentinel-1 channels, following OlmoEarth~\cite{herzog2026olmoearth}.
For Cashew Plantation and SA Crop Type we use the twelve Sentinel-2 bands and drop the cloud-probability layer; EuroSAT keeps all 13 bands, including the B10 cirrus band.
Classification images are resized to $224{\times}224$, a sevenfold upsampling for the $32{\times}32$ So2Sat patches; segmentation tiles are used at their native $256{\times}256$.
Each band is normalized with GEO-Bench's own mean and standard deviation; for segmentation it is first clipped to the 1st and 99th percentile.
Classification and segmentation use different heads and schedules (Tab.~\ref{tab:impl_details}): a linear head on the class token for classification, and a U-Net decoder with deep supervision for segmentation.

\paragraph{Baselines.}
The Earth-observation foundation models, frozen and fully fine-tuned, are quoted from OlmoEarth~\cite{herzog2026olmoearth}, which evaluates all of them on the same GEO-Bench splits; the So2Sat result of Galileo comes from its own paper~\cite{tseng2025galileo}.
OlmoEarth does not report Galileo on ForestNet, so we fine-tuned it ourselves; it is not pretrained on Landsat, so the six bands enter through the Sentinel-2 inputs of matching wavelength.
We picked its learning rate on validation from $\{3{\times}10^{-5}, 10^{-4}, 3{\times}10^{-4}\}$.
ChannelViT-S and ChA-MAEViT-S are trained from scratch with the authors' code and recipe.
On the two segmentation tasks, ChannelViT is a ViT-L/16 trained from scratch with the decoder, loss, optimizer and schedule of mcDINO.
ResNet-18 trains from scratch for 60 epochs on the classification tasks and as the encoder of a U-Net on the segmentation tasks.
DINOv3-EF shares the backbone, LoRA and recipe of mcDINO, but fuses all bands in the patch embedding.
\subsection{Histopathology details}\label{app:histo}
This section gives the training details of the histopathology experiments of Sec.~\ref{sec:histopathology}.

Slides are treated as bags for multiple-instance learning: each sampled patch is one instance, and a gated-attention pooling head~\cite{ilse2018abmil} turns the patch tokens into the slide logit.
The input is a single RGB stream, so there is no channel fusion.
Both LoRA models train for at most 50 (PANDA) or 100 (CAMELYON16) epochs (details in Tab.~\ref{tab:impl_details}).
Training stops early on the validation balanced accuracy of the EMA weights, with a patience of 8 epochs for PANDA and 10 for CAMELYON16; the test split is scored once, at the best epoch.
ResNet-18 uses the same recipe with all weights trained, but runs the full schedule without early stopping: on CAMELYON16 its validation accuracy stays at chance for the first 75 epochs, so the patience rule would end training before it starts to learn.
Each step processes one slide per GPU, and gradients are accumulated over 8 slides.
Augmentation: per-patch flips and 90° rotations, plus stain jitter in HED colour space ($\sigma{=}0.05$).

\section{Fusion analysis}\label{app:fusion_analysis}           %
\begin{figure*}[t]
\centering
\includegraphics[width=\linewidth]{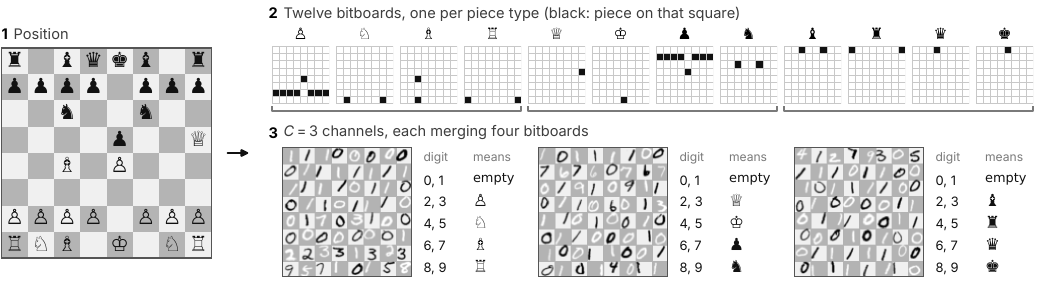}
\caption{\textbf{From bitboards to channels.}
A position (1) is stored as twelve bitboards (2).
Merging groups of bitboards generalizes to $3\leq C\leq 12$ input channels, here $C{=}3$ (3).
In a channel, every square shows a handwritten digit that encodes which piece of the group stands on it.}
\label{fig:chess_channels}
\end{figure*}

\subsection{Chess puzzles}\label{app:chess}

\subsubsection{Positions}
Each task difficulty (check, checkmate, mate-in-1) is a binary classification dataset.
For each, we sample 500,000 positive board positions and verify their labels with the move generator of \texttt{python-chess}~\cite{fiekas_python_chess}.

\subsubsection{Hard negatives}
Negatives sampled independently of the positives would let a model cheat, since confounders such as the number of pieces on the board correlate with the label.
To ensure that the model has to learn the task, we derive one hard negative from each positive, by moving a single piece to another square such that the label flips. This reduces the opportunity to exploit shortcuts based on piece counts and other global board statistics.
Each chess dataset thus has $10^6$ positions, half of them positive. We split the data into 980k / 10k / 10k positions for training, validation and test, keeping each positive position and its corresponding hard negative in the same split. We deduplicate the sampled chess positions to prevent data leakage between the splits.

\subsubsection{Channels}
To measure how sensitive each fusion method is to the number of channels, we must vary that number in isolation: the same board and the same task, spread over more or fewer channels.
Chess engines offer a natural way to split a board across channels.
They store a position as twelve \emph{bitboards}: one 64-bit word per piece type and color, with bit $i$ set if such a piece stands on square $i$~\cite{slate1977chess}.
We render each bitboard as one image channel, so all channels are needed to infer the full board state.
Merging neighboring bitboards by using more digits than 0/1 lets us generalize this approach to any number of channels $C\le12$ without changing the information in the input (Fig.~\ref{fig:chess_channels}).
Images are $128{\times}128$ pixels, so that one square is one $16{\times}16$ patch.

In a channel, each square shows a digit that encodes which piece of the channel's group stands on it.
We draw every digit as a random MNIST image~\cite{lecun1998gradient} instead of a computer font.
With a fixed font, a single pixel could identify the piece, and the linear patch embedding in early fusion could easily compress all channels without loss of information. This determinism is unrealistic in practice.
Each piece is assigned a range of digits, \eg 2 and 3 for a white pawn at $C{=}3$, and one of them is drawn at random (Fig.~\ref{fig:chess_channels}).

\begin{figure}[!ht]
\centering
\includegraphics[width=\linewidth]{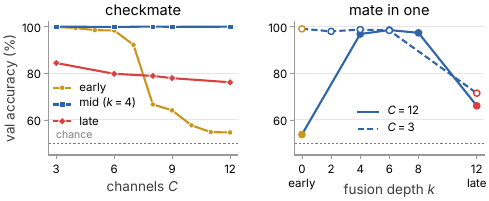}
\caption{\textbf{Chess, more runs.} Left: accuracy against the number of channels $C$.
Right: accuracy against fusion depth $k$.
Best validation accuracy of one seed.}
\label{fig:chess_ablation}
\end{figure}

\subsubsection{Results}
All variants adapt DINOv3 ViT-B/16 ($L{=}12$) with the mcDINO recipe (LoRA $r{=}8$, Muon + AdamW at $5{\times}10^{-4}$, EMA 0.999) at batch size 256 for 10 epochs.
Besides the task label, every variant is trained with the same two auxiliary per-square losses (piece type, attacked squares),
so all fusion depths receive the same supervision.
Mid fusion is at $k{=}4$, which is also the block where the alignment of the frozen ViT-B peaks (\cref{app:cka}, Tab.~\ref{tab:appx_chess}).
Fig.~\ref{fig:chess_ablation} extends Fig.~\ref{fig:where_to_fuse}b to more channel counts and fusion depths.

\subsubsection{Early-fusion initialization and late-fusion head capacity}
Tab.~\ref{tab:app_chess_capacity} tests whether early and late fusion fall behind for reasons other than where they fuse, on mate-in-1 with $C{=}8$ and $C{=}12$.
With $C\neq3$, early fusion needs a $C$-channel patch embedding, which our baseline initializes randomly.
We test two initializations that instead keep the pretrained filters: \emph{weight expansion}, where the filter of channel $c$ is initialized from the pretrained filter of RGB channel $c \bmod 3$, scaled by $3/C$, and a \emph{learned $C$-to-3 projection}, a $1{\times}1$ convolution initialized to the channel mean in front of the unchanged pretrained embedding.
Neither helps: weight expansion matches random initialization at both channel counts, and the projection is worse, by 2 points at $C{=}12$ and 9 at $C{=}8$.
In late fusion, the channels meet only after the last block.
Replacing the linear prediction head with a two-layer MLP head adds nonlinear cross-channel interactions and raises the accuracy at $C{=}12$ from 66.1 to 74.0, still far below mid fusion.
Making the head even larger, \eg adding transformer blocks, would turn late fusion back into a mid-fusion architecture, but with blocks trained from scratch instead of pretrained, and adds cost on top of the already high cost of late fusion.

\begin{table}[!ht]
\centering
\footnotesize
\setlength{\tabcolsep}{4pt}
\begin{tabular*}{\linewidth}{@{\extracolsep{\fill}}l l c cc@{}}
\toprule
Fusion & Variant & Cost & $C{=}8$ & $C{=}12$ \\
\midrule
Early ($k{=}0$) & Random patch embedding & 1.0$\times$ & 61.3 & 53.5 \\
& Pretrained weight expansion & 1.0$\times$ & 61.8 & 53.7 \\
& Learned $C$-to-3 projection & 1.0$\times$ & 52.3 & 51.6 \\
\midrule
Late ($k{=}12$) & Linear prediction head  & 12.0$\times$ & 68 & 66.1 \\
& Two-layer MLP head (width 768) & 12.0$\times$ & -- & 74.0 \\
\midrule
\textbf{Mid ($k{=}4$)} & \textbf{mcDINO} & 4.7$\times$ & \textbf{98} & \textbf{98} \\
\bottomrule
\end{tabular*}
\caption{\textbf{Chess, early-fusion initialization and late-fusion head capacity}, mate-in-1, DINOv3 ViT-B/16 ($L{=}12$).
Accuracy: best validation accuracy (EMA weights).
Cost: block evaluations per image relative to early fusion at $C{=}12$, $(kC+L-k)/L$.}
\label{tab:app_chess_capacity}
\end{table}
\subsection{Fusion ablations}\label{app:fusion}

\subsubsection{Fusion depth}
Tab.~\ref{tab:app_fusion_depth} lists the numbers behind Fig.~\ref{fig:where_to_fuse}c,d, with the cost of each depth.
Both datasets peak at $k{=}12$.

\begin{table}[!ht]
\centering
\footnotesize
\setlength{\tabcolsep}{4pt}
\begin{tabular*}{\linewidth}{@{\extracolsep{\fill}}l c cc@{}}
\toprule
Depth $k$ & Cost & JUMP-CP & LLD-MMRI \\
& & {\scriptsize\color{gray}val.\ acc.} & {\scriptsize\color{gray}macro-F1} \\
\midrule
0 \ {\scriptsize\color{gray}early} & 1.0$\times$ & 55.3 & 65.0 \\
2 & 1.6$\times$ & 84.6 & 74.7 \\
4 & 2.2$\times$ & 91.1 & 77.1 \\
8 & 3.3$\times$ & 96.9 & 78.5 \\
12 \ {\scriptsize\color{gray}mcDINO} & 4.5$\times$ & \textbf{98.1} & \textbf{83.9} \\
16 & 5.7$\times$ & 97.3 & 82.8 \\
20 & 6.8$\times$ & 96.0 & 79.5 \\
24 \ {\scriptsize\color{gray}late} & 8.0$\times$ & 72.0 & 75.9 \\
\bottomrule
\end{tabular*}
\caption{\textbf{Fusion depth}, ViT-L/16 ($L{=}24$), $C{=}8$.
Cost: block evaluations per image relative to early fusion, $(kC+L-k)/L$.
JUMP-CP: 100 epochs (Tab.~\ref{tab:microscopy} uses 10).
LLD-MMRI: fold 0.}
\label{tab:app_fusion_depth}
\end{table}

\subsubsection{Fusion operation}
At fusion layer $k$, mcDINO fuses $C$ tokens into $1$ token via concatenation along the feature dimension and then a linear projection. We ablate different fusion operations in
Tab.~\ref{tab:app_fusion_op}.
Most alternatives fall 10 to 24 points behind on LLD-MMRI and 2 to 6 points behind on So2Sat.
Only attention pooling with four queries or with per-channel weights is on par with concatenation and a linear layer, which is the simplest of the three.

\begin{table}[!ht]
\centering
\footnotesize
\setlength{\tabcolsep}{3pt}
\begin{tabular*}{\linewidth}{@{\extracolsep{\fill}}l l cc@{}}
\toprule
Fusion operation & Knows channel & LLD-MMRI & So2Sat \\
& identity by& {\scriptsize\color{gray}macro-F1} & {\scriptsize\color{gray}acc.} \\
\midrule
Mean                                   & --                   & 60.3 & 58.5 \\
Self-attention                         & --                   & 71.3 & 59.9 \\
\midrule
Attention pooling, 1 query             & embedding            & 61.7 & 59.8 \\
Attention pooling, 4 queries           & embedding            & 80.9 & \textbf{65.9} \\
Gated attention pooling~\cite{ilse2018attention} & embedding  & 68.3 & 60.0 \\
Self-attention                         & embedding            & 61.9 & 62.5 \\
Self-attention                         & RoPE                 & 73.4 & 62.3 \\
Attention pooling                      & per-channel weights  & \textbf{84.0} & 64.0 \\
\textbf{Concat.\ + linear (ours)}      & per-channel weights  & \underline{83.9} & \underline{64.6} \\
\bottomrule
\end{tabular*}
\caption{\textbf{Fusion operation} at $k{=}12$, all else fixed.
Attention pooling: learned queries attend over the $C$ tokens of a patch.
Self-attention: one transformer block over these tokens, then their mean.
LLD-MMRI: fold 0. So2Sat: test set, mean over seeds where available.}
\label{tab:app_fusion_op}
\end{table}
\subsection{Channel alignment details}\label{app:cka}

In \cref{sec:alignment},
we showed that the alignment $A(l)$ of channels in a frozen DINOv3 peaks in the middle of the network and that mid fusion works best near this peak.
Here, we first give implementation details of $A(l)$.
Then, we provide the per-dataset values behind Fig.~\ref{fig:alignment},
show alignment v/s performance curves for four datasets with a trained depth sweep,
and show how the peak shifts with backbone size.
Finally, we compare $A(l)$ with a dense trained depth sweep on our controlled chess experiments.

\subsubsection{Implementation details}
We feed each channel separately through the frozen backbone as a grayscale image, repeated over the three input channels. %
After block $l$, channel $m$ gives a token matrix $X_m^l \in \mathbb{R}^{n \times d}$ with one row per patch, the same $n$ patches for every channel.
For two channels, linear CKA~\cite{kornblith2019similarity} is $\mathrm{CKA}(X_a, X_b) = \frac{\lVert \tilde X_a^\top \tilde X_b \rVert_F^2}{\lVert \tilde X_a^\top \tilde X_a \rVert_F \, \lVert \tilde X_b^\top \tilde X_b \rVert_F}$,
with $\tilde X$ the column-centered matrix.
It compares the two channels' patch-to-patch similarity structure.
$A(l)$ is its mean over all $C(C-1)/2$ channel pairs.
We take the peak over blocks $0$ to $L-1$ (at the last block, tokens become near-global, so $A(l)$ rises even between patches at different positions).

We compute $A(l)$ on patches that show the content of interest:
patches in and around the lesion or organ in radiology,
patches covering single cells in microscopy, and
random patches per image in remote sensing.
This gives 20k--100k patches per dataset, from a few hundred cases or a few thousand cells or images.
On Cashew Plantation, we drop band B8A, an exact copy of B08 in the benchmark files.

The peak alignment block is insensitive to these choices:
(a) SVCCA~\cite{raghu2017svcca} (mean canonical correlation of the top 32 principal components) peaks between blocks 10 and 14 on nine of the eleven datasets.
(b) Restricting the patches to those entirely inside the organ or cell leaves the CKA peak at the same block on all radiology and microscopy datasets except CellPHIE (block 6 vs.\ 14).

\subsubsection{Alignment and trained fusion depth}
\begin{figure}[t]
  \centering
  \includegraphics[width=\linewidth]{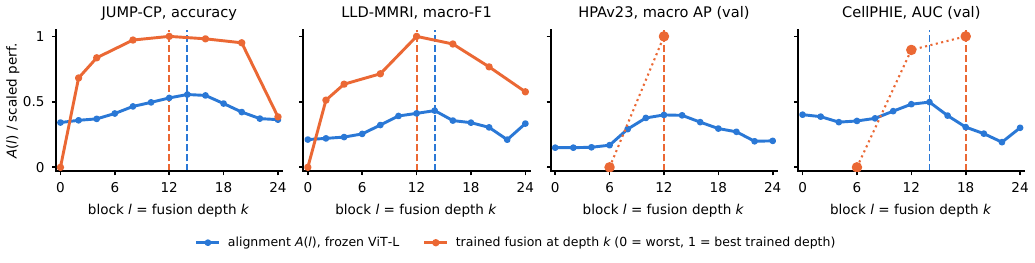}
  \caption{Alignment $A(l)$ of frozen DINOv3 ViT-L (blue) and trained fusion performance at depth $k$ (orange), min--max scaled per dataset (0: worst, 1: best trained depth; absolute scores in \cref{fig:where_to_fuse} and \cref{tab:alignment}). Dashed: alignment peak and best trained depth; on HPAv23 both lie at block 12. HPAv23 and CellPHIE: validation scores.}
  \label{fig:appx_sweeps}
\end{figure}

Table~\ref{tab:alignment} lists the alignment and the best trained fusion depth for every dataset.
The best depth comes from depth sweeps on JUMP-CP and LLD-MMRI ($k \in \{0, 2, 4, 8, 12, 16, 20, 24\}$), HPAv23 ($k \in \{6, 12\}$) and CellPHIE ($k \in \{6, 12, 18\}$), and elsewhere from the early ($k = 0$) and mid ($k = 12$) fusion arms of the main tables. %
Fig.~\ref{fig:appx_sweeps} shows the four datasets with a sweep.
On each, the alignment peak lies in the range of depths where trained fusion is close to its best, within four blocks of the best depth (CellPHIE: peak at 14, best at 18).

\begin{table}[t]
  \centering
  \footnotesize
  \setlength{\tabcolsep}{3.5pt}
  \begin{tabular}{@{}lccccc@{}}
  \toprule
  Dataset & $A(0)$ & $\max A$ & $\arg\max A$ & best $k$ & MF$-$EF \\
  \midrule
  PI-CAI~\cite{saha2024artificial} & 0.04 & 0.47 & 14 & 12$^\dagger$ & $+5.3$ \\
  LLD-MMRI~\cite{lou2025sdr} & 0.21 & 0.43 & 14 & 12 & $+19.4$ \\
  ODELIA~\cite{muller2025european} & 0.90 & 0.94 & 10 & 12$^\dagger$ & $+2.0$ \\
  BraTS~\cite{baid2021brats} & 0.14 & 0.69 & 14 & 12$^\dagger$ & $+0.3$ \\
  MAMA-MIA~\cite{garrucho2026mama} & 0.81 & 0.87 & 12 & 12$^\dagger$ & $+0.3$ \\
  \midrule
  JUMP-CP~\cite{chandrasekaran2024three} & 0.34 & 0.56 & 14 & 12 & $+66.4$ \\
  HPAv23~\cite{thul2017subcellular} & 0.15 & 0.40 & 12 & 12 & $+1.8$ \\
  CellPHIE~\cite{agrawal2026chammi} & 0.40 & 0.50 & 14 & 18 & $+6.1$ \\
  \midrule
  So2Sat~\cite{zhu2020so2sat} & 0.49 & 0.65 & 10 & 12$^\dagger$ & $+10.6$ \\
  ForestNet~\cite{irvin2020forestnet} & 0.54 & 0.75 & 10 & 12$^\dagger$ & $+11.2$ \\
  Cashew~\cite{lacoste2023geo} & 0.41 & 0.79 & 9 & 12$^\dagger$ & $+3.1$ \\
  \bottomrule
  \end{tabular}
  \caption{Alignment of frozen DINOv3 ViT-L features per dataset.
  $A(0)$: alignment of the input patch embeddings; $\max A$, $\arg\max A$: peak value and block of $A(l)$ (blocks 0--22).
  Best $k$: best trained fusion depth, from a depth sweep or, $^\dagger$, the better of the early and mid fusion arms.
  MF$-$EF: gain of mid over early fusion in the main tables' metric.}
  \label{tab:alignment}
\end{table}

\subsubsection{Backbone size}
\begin{figure}[t]
  \centering
  \includegraphics[width=\linewidth]{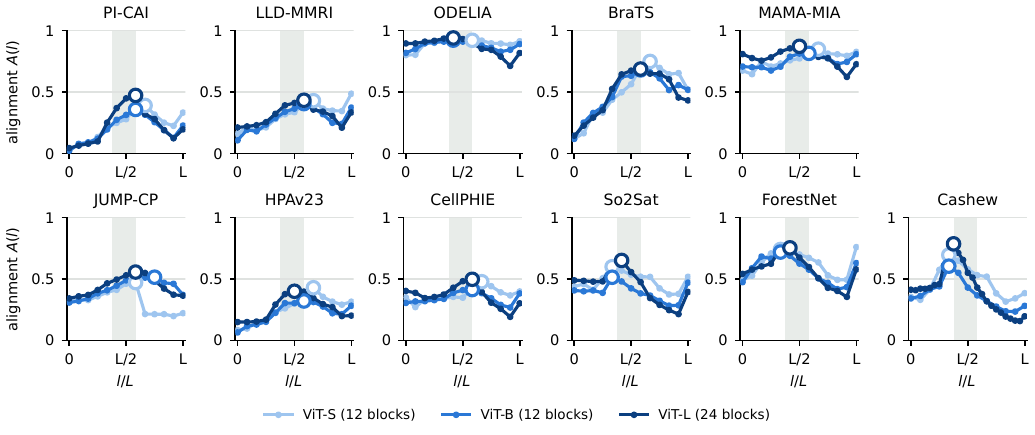}
  \caption{Alignment $A(l)$ of frozen DINOv3 ViT-S/16, ViT-B/16 (12 blocks) and ViT-L/16 (24 blocks) against relative depth $l / L$. Top: radiology; bottom: microscopy and remote sensing. Open circles: peaks over blocks $0$ to $L-1$; shaded: peak range of ViT-L (blocks 9--14). At the last block, tokens become near-global and $A(l)$ rises for every backbone.}
  \label{fig:appx_backbones}
\end{figure}

For the 12-block ViT-S and ViT-B, $A(l)$ also peaks in the middle of the network, at blocks 4--9, \ie at a third to three quarters of the depth (Fig.~\ref{fig:appx_backbones}).
The peak is earliest, at block 4, on the three remote-sensing datasets.
The peak thus lies around the middle of the network at all three model scales.
This suggests that mid fusion (rather than early or late fusion) suits backbones of different sizes.

\subsubsection{Chess}
On the chess task of \cref{app:chess}, $A(l)$ of the frozen ViT-B peaks at block 4 for every channel count $C$.
This peak lies inside the range $k = 1$ to $8$ where trained mid fusion reaches 95--98\% accuracy,
while early and late fusion reach only 54 and 66\% (Table~\ref{tab:appx_chess}).
Thus, across eleven datasets, three backbones and also on our controlled chess experiments, the alignment peak marks the middle range of depths where fusion works well.

\begin{table}[t]
  \centering
  \footnotesize
  \begin{tabular}{@{}lcccccc@{}}
  \toprule
  $k$ & 0 & 1 & 4 & 6 & 8 & 12 \\
  \midrule
  $A(k)$ & 0.05 & 0.56 & \textbf{0.74} & 0.57 & 0.13 & 0.10 \\
  accuracy (\%) & 54 & 95 & 98 & \textbf{98.5} & 97 & 66 \\ 
  \bottomrule
  \end{tabular}
  \caption{Chess (mate in 1, $C = 12$, DINOv3 ViT-B/16): alignment of the frozen backbone after block $k$ and validation accuracy of trained fusion at depth $k$ ($k = 0$: early, $k = 12$: late fusion; \cref{fig:chess_ablation}). Bold: maxima.}
  \label{tab:appx_chess}
\end{table}

\end{document}